\documentclass[12pt,a4paper]{article}

\usepackage[T1]{fontenc}
\usepackage[utf8]{inputenc}
\usepackage[a4paper,margin=2.5cm,includeheadfoot]{geometry}
\usepackage{amsmath}
\usepackage{amsthm}
\usepackage{amssymb}

\usepackage{newtxtext,newtxmath}
\usepackage{bm}
\usepackage{graphicx}
\usepackage{booktabs}
\usepackage{array}
\usepackage[authoryear,round]{natbib}
\usepackage{setspace}
\usepackage[labelfont=bf,labelsep=space]{caption}
\usepackage{microtype}
\usepackage{url}

\newtheorem{assumption}{Assumption}
\newtheorem{theorem}{Theorem}
\newtheorem{lemma}{Lemma}
\newtheorem{remark}{Remark}

\newcommand{\nomentry}[2]{\par\hangindent=\dimexpr0.95in+5pt\relax \hangafter=1 \noindent\makebox[0.95in][l]{#1}\hspace{5pt}#2\par}

\title{Event-Triggered Near-Optimal Tracking Control for Roll-to-Roll Slot Die Coating Systems via Disturbance Observer and Actor-Critic Learning}
\author{\normalsize Zhonghao~Sun$^{1}$, Hao~Ji$^{2}$, Tengyang~Gong$^{2}$, Hanbo~Ma$^{2}$, Ningwei~Bai$^{3}$, and Zezhi~Tang$^{3,*}$}
\date{}

\begin{document}
\maketitle
\begin{center}
\begin{minipage}{0.88\textwidth}
\small\raggedright
$^{1}$\,College of Design and Engineering, National University of Singapore, 21 Lower Kent Ridge Road, Singapore\\
$^{2}$\,Department of Electrical and Electronic Engineering, The University of Manchester, Manchester M13 9PL, U.K.\\
$^{3}$\,Department of Computer Science, University College London, 66--72 Gower St, WC1E 6BT, U.K.\\
$^{*}$\,Corresponding author: Zezhi~Tang, \texttt{zezhi.tang@ucl.ac.uk}
\end{minipage}
\end{center}

\begin{abstract}
This paper regulates wet film thickness in roll-to-roll slot die coating, a pre-metered process perturbed by periodic gap and pump-rate oscillations. The contribution is an event-triggered, near-optimal regulator that uses the line's only measurement, the mean grey level of backlit web images, and learns its gain online without a probing signal. A third-order disturbance observer is recast in output-feedback error coordinates, with accuracy in scaled coordinates of order $\nu^{3}$, $\nu^{2}$ and $\nu$ for the state and disturbance estimates, constants uniform in the observer time constant. An actor-critic law holds its weights between triggers and updates them once per trigger by concurrent learning, so the cost of an update, dominated by extrapolation to a fixed offline set, is paid only then. A sufficient condition on the margin is derived, and the loop is proved uniformly ultimately bounded as a hybrid system. On the identified dynamics the film is held to $0.0035\%$ of the $5$~$\mu$m target against $0.057\%$ in open loop, with $58\%$ of updates skipped, the gain within $0.25\%$ of the Riccati optimum, and a mid-run recipe change absorbed.
\end{abstract}


\vspace{6pt}

\section*{Nomenclature}
\begingroup
\small
\setlength{\parindent}{0pt}
\setlength{\parskip}{1.5pt}
\raggedright
\nomentry{\(a_{1},a_{2},b\)}{coefficients and input gain of the design model \eqref{eq:plant}}
\nomentry{\(x\), \(A\), \(B\)}{state, system matrix and input matrix of the design model \eqref{eq:plant}}
\nomentry{\(J\), \(Q\), \(R\)}{cost \eqref{eq:cost} and its weights on the state error and on the learned input}
\nomentry{\(e\), \(\hat e\)}{thickness error \eqref{eq:e_def}; saturated observer state entering the learning module}
\nomentry{\(z_{1},z_{2},\hat\omega\)}{observer state and disturbance estimate; \(\tilde z\), \(\tilde\omega\) their errors}
\nomentry{\(\nu\), \(P_{s}\), \(c\)}{observer time constant (the bandwidth is \(1/\nu\)); Lyapunov matrix of the scaled observer error and the constant \(c=2\|P_{s}B_{o}\|c_{s}\) of Lemma~\ref{lem:obs}}
\nomentry{\(\Theta_{v},\Theta_{c},\Theta^{*}\)}{critic, actor and Riccati weights; \(\tilde\Theta\) their error; \(\bar\Theta_{c}\), \(M_{\theta}\) the bounds of Lemma~\ref{lem:weights}}
\nomentry{\(\Gamma\), \(\mathcal{Z}\), \(N\)}{adaptation gain, offline data set and its cardinality; \(\alpha_{\psi}\) its excitation bound \eqref{eq:rank_condition}}
\nomentry{\(\sigma\), \(\beta_{val}\)}{triggering margin and its level; \(\bar\sigma\) the cap \eqref{eq:sigmabar}; \(\Phi_{\sigma}=\|\Theta_{c}\|\sigma\)}
\nomentry{\(g_{M}\), \(L_{a}\)}{design constants of the margin, which are not plant bounds}
\nomentry{\(T_{s}\), \(\kappa\), \(M_{e}\)}{sampling period, jump step (\(\kappa=T_{s}\)) and bound on \(\|\dot{\hat e}\|\)}
\nomentry{\(M_{1},M_{2},M_{3}\)}{saturation limits \eqref{eq:saturation}; \(M_{f}\), \(M_{g}\) those of the observer's own design model; \(\Gamma_{\max}\) the projection bound}
\nomentry{\(a_{e},a_{z},a_{s}\)}{constants of the input-deviation bound \eqref{eq:ae_az}}
\nomentry{\(\kappa_{e}\), \(L_{\psi}\)}{\(\|PB\|\), and the Lipschitz constant of the actor map}
\nomentry{\(\alpha_{e}\), \(\Delta\)}{dissipation rate and residual of \eqref{eq:alpha_e}; \(\alpha_{\theta},\gamma_{3},\gamma_{4}\) the constants of \eqref{eq:vtheta_dot}}
\endgroup

\section{Introduction}
\label{sec:introduction}

Roll-to-roll slot die coating is the standard way of depositing a thin liquid film onto a moving web. The coating liquid is extruded through the slot between two die lips into the gap between the die and the substrate, where it forms a coating bead that is dragged away as a wet layer, then dried and rewound \citep{Review, Li_2020, Scalable}. Because the feed is pre-metered, the wet thickness is set by the ratio of the flow rate to the web speed, which makes the process accurate and economical at high throughput and is why it is used for lithium-ion electrodes, perovskite and organic photovoltaics, optical and barrier films, and flexible electronics \citep{Li_2020, Scalable, Reynolds2021}. Thickness is the quality variable: in a battery electrode the coat weight sets the trade-off between energy and power density and determines the impedance of the cell, so lines are run to a coat-weight tolerance of a fraction of a percent \citep{Reynolds2021}, while in an optical or a barrier layer a deviation of the same order shifts the interference colour or the permeation rate. The film has to be held to well under one percent of its target, continuously, over a full roll of web.

Inside the operating window, whose lower boundary is the low-flow limit and whose upper boundary is set by air entrainment at high web speed \citep{LowFlowTheory, LowFlowDiluteSolutions, Review}, the wet thickness obeys \(h=Q/(Vw)\), with \(Q\) the flow rate, \(V\) the web speed and \(w\) the coated width. A relative error in the pump rate therefore appears directly as a relative error in thickness, and the three inputs are not interchangeable: the pump rate and the web speed set the thickness, whereas the gap sets the position inside the window and, with the lip geometry and the web tension, the sensitivity of the bead to perturbations \citep{FlowEffect, ResponseGapDisturbances}. Regulation is consequently a disturbance-rejection problem: the geometry is fixed, the perturbations are small and periodic, and the quantity to be held has to stay within a tenth of a percent.

Two mechanisms dominate, and both are periodic. Rollers that are not perfectly round and variations of the web thickness modulate the bead and appear as a sinusoidal thickness variation at the rotation frequency \citep{ResponseGapDisturbances, FlowEffect, ResponsePeriodicDisturbances}; the stepper drive of the pump and the stick-slip of a syringe plunger produce periodic pressure and flow pulsations \citep{Zeng2015, Capes1995}. Both are of order \(0.1\)--\(1\%\) of the target but persist at frequencies fixed by the mechanics, where error feedback attenuates them only in proportion to the loop gain. A disturbance observer (DOB) estimates the lumped disturbance from the measured output and cancels it in the control channel, which reacts faster and is less conservative than feedback alone \citep{DOBCOverview, DOBCMethod, DOBCApplication, Event, ResponsePeriodicDisturbances, Xu2021DisturbanceObserver, Sasaki2020DOB, Tang2019AMB}.

For slot die coating, a DOB-based optimal tracking control (DOBOTC) scheme was developed in \citet{Roll} on a data-driven state-space model identified from images of the coated film, with related tracking designs in \citet{SlotTracking, TimeDelay}. Its laws are updated continuously, at the sampling rate of the line, which is expensive for a controller that shares a real-time target with the motion system, and its analysis is of bounded-input--bounded-output type. On the learning side, actor-critic reinforcement learning (RL) and adaptive dynamic programming approximate the optimal policy online \citep{RL, RLSurvey, ACSurvey, Lewis2012, Zhao2017ObserverCritic, Chan2026ADPManipulators, Chan2026ADPRobotics, Tang2024Stabilization, Tang2024MismatchedTracking}, minimizing the Bellman residual and so avoiding an explicit solution of the Hamilton--Jacobi--Bellman equation \citep{VamvoudakisLewis2010}. Standard convergence arguments invoke a persistence-of-excitation (PE) condition that is hard to verify online, and the probing signals used to enforce it perturb the process: on a coating line every probing signal is a thickness defect. Concurrent learning and simulation of experience enrich the adaptation data instead \citep{NoPE, ADP}, and in \citet{RLADP} an extended state observer was combined with an RL disturbance-rejection scheme, but that framework is neither event-triggered nor specific to coating.

Event-triggered control updates the controller or the learning law only when a state-dependent condition is violated \citep{Tabuada2007, EventADP, AdCritic, Girard2015, Sathishkumar2022ET, Hu2017IntermittentET}. The closest design is the event-triggered DOB-based RL backstepping scheme of \citet{ET_DOBRL_Backstep}, which uses no fixed offline data set. Neither it nor \citet{Roll} combines coating-specific error dynamics, an output-feedback observer and a uniformly ultimately bounded (UUB) certificate for the event-triggered learning loop. Table~\ref{tab:prior} summarizes the position of this paper.

Since the model is known and the cost quadratic, the optimal policy follows from an algebraic Riccati equation (ARE), so the purpose of learning it online requires an argument. Section~\ref{subsec:whyRL} gives one, and it is narrow: of the four premises behind the closed form, only a change of the cost during operation is relaxed, and the learned gain is shown to stay at the nominal Riccati gain under mismatch (Section~\ref{subsec:robust}). No model-free claim is made.

This paper investigates event-triggered near-optimal thickness regulation for a roll-to-roll slot die coater, with the thickness dynamics written in error coordinates as a second-order system with a matched lumped disturbance. The loop combines a high-gain DOB in output-feedback form adapted from \citet{Roll}, an actor-critic law that extrapolates the Bellman residual to a fixed offline data set, and an event-triggering condition on the variation of the observed state. The contributions are as follows.
\begin{enumerate}
\item An event-triggered DOB-RL architecture for roll-to-roll slot die coating, in which the observer of \citet{Roll} is recast in output-feedback, error-coordinate form and embedded in an event-triggered actor-critic loop, so that a single camera measurement serves both compensation and learning. The estimation error is bounded in one scaled coordinate system for the three channels, with errors of order $\nu^{3}$, $\nu^{2}$ and $\nu$ in the observer time constant and constants uniform in it.
\item A simulation-of-experience actor-critic law whose excitation requirement is verified offline on a fixed data set, so that no online PE condition and no probing signal are needed. The weights are held constant between triggers and updated by one integration step of the continuous-time law at each trigger, and the loop is analyzed as a hybrid system, so that the certificate refers to the law the controller executes.
\item An event-triggering condition on the observed state that skips a large fraction of the potential weight updates, the saving being the whole update evaluation rather than the evaluation of the actor: at the margin used, the mean cost per decision instant falls by a factor of \(2.4\). The margin is not free either, since condition (C1) is derived, has a closed form in the design constants, and the reported run uses the largest margin it admits.
\item A composite Lyapunov analysis proving the closed loop UUB with an explicit residual set, and near-optimality verified against the Riccati solution rather than asserted, the learned gain being within \(0.25\%\) of the optimal one. On the identified dynamics the film is held to a small fraction of a percent of the target against an open-loop variation an order of magnitude larger, and a mid-run change of the coat-weight recipe is absorbed by the law without a scheduling table.
\end{enumerate}

\begin{table}[!t]
\centering
\caption{Position of the paper with respect to the closest reported designs, as described in the cited works. ``---'' means the property is not claimed by the cited design.}
\label{tab:prior}
\small
\begin{tabular}{@{}>{\raggedright\arraybackslash}p{4.4cm}cccccc@{}}
\toprule
Design & Event & Output & No online & Coating & UUB & Zeno \\
 & triggered & feedback & PE condition & specific & certificate & analysis\\
\midrule
\citet{Roll} (DOBOTC) & --- & --- & n/a & yes & BIBO & n/a\\
\citet{RLADP} (ESO + RL) & --- & --- & yes & --- & yes & n/a\\
\citet{EventADP}, \citet{AdCritic} (event ADP) & yes & --- & --- & --- & yes & yes\\
\citet{ET_DOBRL_Backstep} (ET DOB-RL) & yes & --- & --- & --- & yes & yes\\
This paper & yes & yes & yes & yes & yes & yes \\
\bottomrule
\end{tabular}
\end{table}

\section{The Coating Line and Its Disturbances}
\label{sec:process}

\subsection{The Coating Process and Its Operating Window}
\label{subsec:window}

Fig.~\ref{fig:process}(a) shows the arrangement. The die is held at a distance \(H_{0}\), the coating gap, above the web. The liquid is fed at a volumetric rate \(Q\), spreads under the lips and forms the coating bead, a meniscus bounded upstream and downstream by the free surface, by the two lips and by the moving substrate \citep{LowFlowTheory, Review}. The bead is dragged out of the gap as a wet film of thickness \(h\) that is dried downstream. The process is pre-metered: all the liquid that is fed is carried away by the web, so mass conservation gives
\begin{equation}
h=\frac{Q}{Vw},
\label{eq:mass_balance}
\end{equation}
with \(V\) the web speed and \(w\) the coated width. The wet thickness is therefore set by the pump rate and the web speed and is, to first order, independent of the gap. Taking the logarithmic derivative of \eqref{eq:mass_balance}, \(dh/h=dQ/Q-dV/V-dw/w\): a \(1\%\) error in the flow rate is a \(1\%\) error in thickness. A coat-weight tolerance of a fraction of a percent is thus a flow-metering requirement of the same order, and the regulation problem is a rejection problem around a fixed operating point rather than a tracking problem over a wide range.

The operating point has to lie inside the coating window. Its lower boundary is the low-flow limit, at which the upstream meniscus is drawn into the gap and the bead breaks into rivulets or entrains air \citep{LowFlowTheory, LowFlowDiluteSolutions}; its upper boundary is set by air entrainment at high web speed and by the vacuum or pressure limits of the bead \citep{Review}. Inside the window the bead is steady and two-dimensional, which is the condition for a uniform film; outside it the film is defective whatever the control law does. The gap enters the problem here rather than in \eqref{eq:mass_balance}: it fixes the position of the operating point inside the window and, with the lip geometry and the web tension, the sensitivity of the bead to perturbations \citep{FlowEffect, ResponseGapDisturbances}. This separation is what makes the coating gap a control input of a different kind from the pump rate: the pump rate sets the thickness, the gap sets the margin by which the bead tolerates the perturbations that are about to be discussed.

\subsection{The Coating Line and the Measurement of Thickness}
\label{subsec:platform}

\begin{figure}[!tb]
\centering
\includegraphics[width=0.70\textwidth,height=0.72\textheight,keepaspectratio]{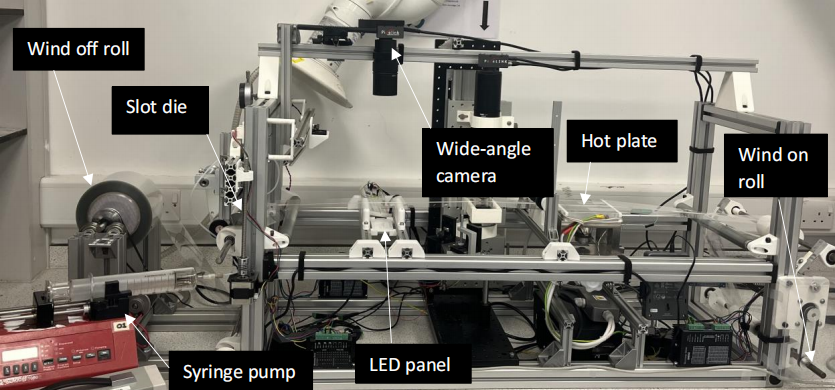}
\caption{The in-house roll-to-roll slot die coater on which the records of this paper were taken, reproduced from \citet{Roll}. The web is unwound from the left-hand roll, coated by the 10-mm slot die head fed by the syringe pump, dried on the hot plate and rewound on the right; the coated web is imaged through the LED panel by the wide-angle camera on the gantry. The pump rate, the coating gap and the web speed are driven from the LabVIEW station of Fig.~\ref{fig:process}(a).}
\label{fig:rig}
\end{figure}

\begin{figure}[!tb]
\centering
\includegraphics[width=0.70\textwidth,height=0.72\textheight,keepaspectratio]{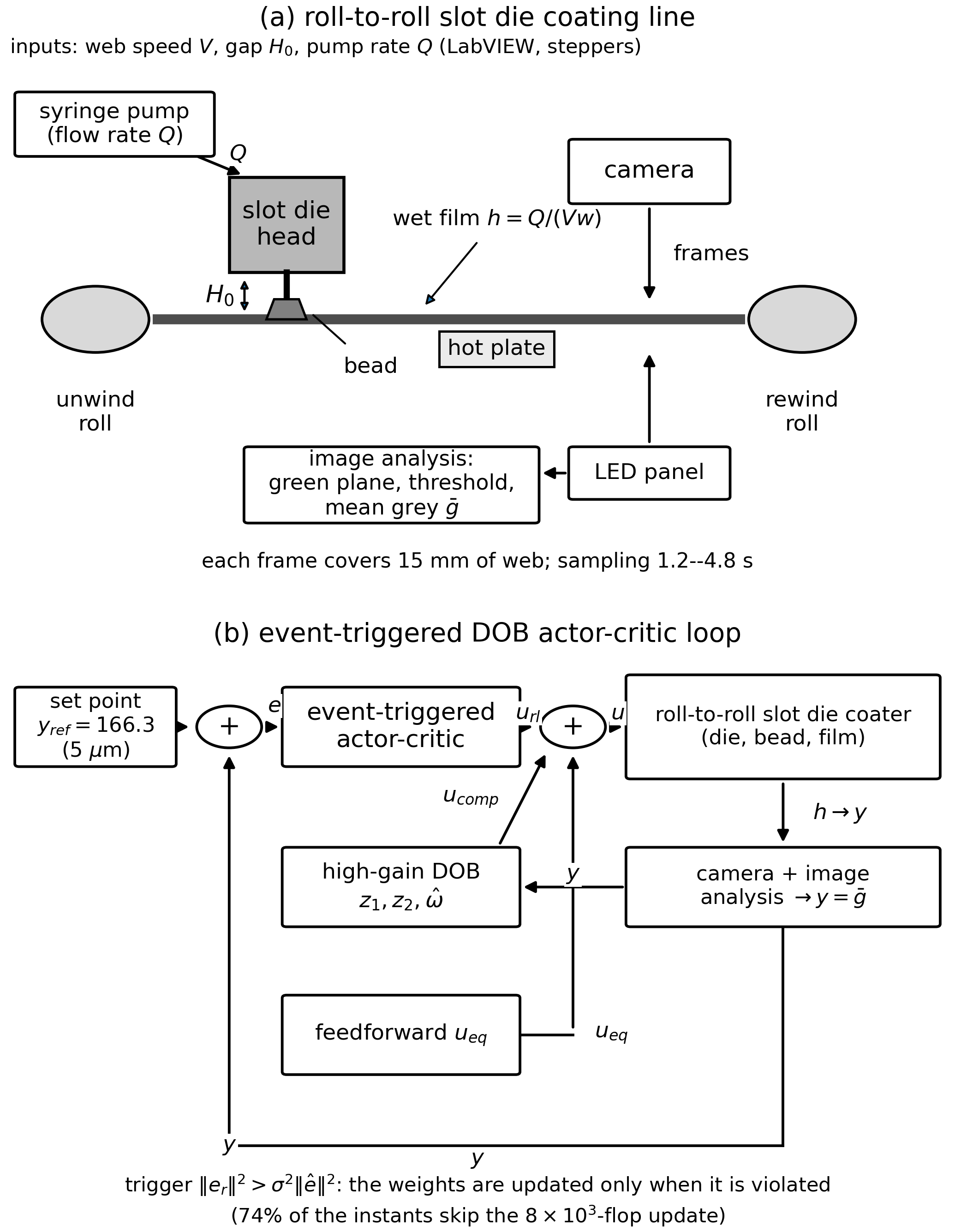}
\caption{(a) The roll-to-roll slot die coater of \citet{Roll}: the coating liquid is fed by a syringe pump into the slot die head, forms the bead in the gap above the web, is dried on the hot plate and rewound; the thickness is inferred from backlit camera images of the coated web. (b) Control architecture implemented on the line: the event-triggered actor-critic and the disturbance observer both work from the measured grey level, and the three terms of the composite control are summed at the actuator.}
\label{fig:process}
\end{figure}

The line on which the model of this paper was identified is the in-house roll-to-roll slot die coater of \citet{Roll}, photographed in Fig.~\ref{fig:rig} and sketched in Fig.~\ref{fig:process}(a). A roll of polyethylene terephthalate film (PMX727/36) is unwound, coated by a 10-mm-wide slot die head, dried on a hot plate and rewound. The coating liquid is a 5~wt\% suspension of 21-nm titanium dioxide with 5~wt\% polyvinylpyrrolidone in ethanol, stirred overnight, chosen to behave like an industrially relevant coating. Three inputs are under computer control: the pump rate, the coating gap and the web speed, driven through a LabVIEW program, stepper motors and a syringe pump with a 6~mL syringe. Each parameter set is held for \(12\)~min to reach steady state and coats \(120\)~mm of web.

The model of this paper is identified from the records taken on this line, and the closed-loop results are obtained by simulation of that model rather than by further experiments. Specifically, the sixteen parameter sets behind the identification and behind the grey-to-thickness calibration are the records of the experiments reported in \citet{Roll}, acquired with the inputs of Fig.~\ref{fig:rig} under computer control and imaged as described below. No new experiment was run for this paper. The experimental content here is therefore the identification and the calibration, while the closed-loop evidence is model-based, with the disturbance, the cost weights and the initial weights listed in Section~\ref{subsec:setup}. Section~\ref{sec:conclusion} lists the absence of a closed-loop run on the line as a limitation.

Thickness is not measured in-line by a thickness gauge but inferred from images of the coated film. A wide-angle camera \(293\)~mm from the die, backlit by an LED panel, captures \(15\)-mm-long regions of the coated web every \(1.21\)--\(4.83\)~s, synchronised with the web speed so that the frames tile the coating without overlap. The green channel is extracted, a threshold separates coating from substrate, and the mean grey level \(\bar g\) of the coated region is recorded, together with its standard deviation. As the film is backlit, \(\bar g\) is a monotone function of the light transmitted through the coating and hence of the wet thickness. The coating width follows from the thresholded region at \(0.0126\)~mm/pixel. Calibrating \(\bar g\) against the thickness computed from \eqref{eq:mass_balance} over sixteen parameter sets gives a power law with \(R^{2}=0.9895\), and the \(5\)-$\mu$m target of the line corresponds to \(\bar g=167.2\). The set point used in this paper is \(y_{d}=166.3\) counts, the value adopted in \citet{Roll}. Around the operating point one count is worth about \(0.030\)~$\mu$m of wet thickness, so \(1\%\) of the set point is \(1.66\) counts, or \(0.05\)~$\mu$m.

Two consequences matter for control. The measurement is slow, one frame every \(1.2\)--\(4.8\)~s against a \(10\)~ms controller period, so between frames the controller runs on its observer, which is why the observer of Section~\ref{subsec:dob} is driven by the measured error alone. The measured signal is also a grey level whose noise is set by the camera and the illumination rather than by the process. Noise of \(10^{-3}\)--\(10^{-2}\) counts is representative and is used in Section~\ref{subsec:robust}.

The dynamics of the line were identified from these records by a subspace method \citet{VanOverschee1994}. Of the state-space models of order one to five fitted to the input-output data, the second-order model reproduced the measured grey level best. The identification is reported in \citet{Roll}. The design model \eqref{eq:plant} is the normalized second-order reduction of that model around the operating point. Table~\ref{tab:rig} collects the operating conditions.

\begin{table}[!tb]
\centering
\caption{Operating conditions of the roll-to-roll slot die coater of \citet{Roll}, on which the identified model and the thickness calibration were obtained.}
\label{tab:rig}
\footnotesize
\setlength{\tabcolsep}{4pt}
\begin{tabular}{@{}lll@{}}
\toprule
Quantity & Symbol & Value\\
\midrule
Liquid density & $\rho$ & \(0.789\)~g/cm$^{3}$\\
Substrate contact angle & $\theta$ & \(66.1^{\circ}\) (SD \(4.1^{\circ}\))\\
Web speed & \(V\) & \(3.1\)--\(12.4\)~mm/s\\
Coating gap & \(H_{0}\) & \(100\)~$\mu$m\\
Die width & \(w\) & \(10\)~mm\\
Target wet thickness & \(h^{*}\) & \(5\)~$\mu$m\\
Mean grey at \(h^{*}\) & \(\bar g^{*}\) & \(167.2\) counts\\
Set point used & \(y_{d}\) & \(166.3\) counts\\
Pump rate for \(h^{*}\) & \(Q\) & \(9.3\)--\(37\)~$\mu$L/min\\
Grey-to-thickness gain & \(\partial h/\partial\bar g\) & \(\approx0.030\)~$\mu$m/count\\
Camera field of view & --- & \(15\)~mm of web\\
Frame interval & --- & \(1.2\)--\(4.8\)~s\\
\bottomrule
\end{tabular}
\end{table}

\subsection{Disturbances in the Gap and the Pump Rate}
\label{subsec:disturbances}

\emph{Gap perturbations.} The gap is set mechanically between the die lip and the web and therefore inherits any imperfection of the web path: rollers that are not perfectly round, an unbalanced roller underneath the die, and variations of the web thickness all modulate \(H_{0}\) \citep{ResponseGapDisturbances, FlowEffect}. A gap oscillation displaces the bead; because the film thickness at the die exit is the flow divided by the speed, the displacement reaches the thickness through the bead rather than through \eqref{eq:mass_balance}, and the result is a sinusoidal component of thickness at the rotation frequency, observed on a coating line by imaging the meniscus \citet{Roll} and in bead simulations \citet{ResponseGapDisturbances, ResponsePeriodicDisturbances}; the contact lines that bound the bead can be extracted from such images automatically \citep{AutomaticDetection}, which is what makes a bead-level measurement of this kind practical.

\emph{Pump perturbations.} The flow rate is set by a pump driven by stepper motors, whose motion is a sequence of discrete steps, so the pressure ripple is periodic at the step rate. A syringe pump adds the stick-slip of the plunger in its barrel and the compliance of the syringe; the resulting pressure fluctuations have been characterised in elastic microchannels \citep{Zeng2015}, and infusion measurements show them as flow boluses at regular intervals \citep{Capes1995}. Both appear directly in \(Q\) and therefore, by \eqref{eq:mass_balance}, directly in the thickness.

The perturbations are periodic and persistent, at frequencies fixed by the mechanics rather than by the recipe, so a controller without a model of them can only attenuate them by feedback at those frequencies; they are small, a gap oscillation of a few micrometres in a \(100\)-$\mu$m gap or a pump ripple of a fraction of a percent giving thickness variations of order \(0.1\)--\(1\%\) of the target; and they enter in different channels, the gap perturbation through the bead and the pump perturbation through the flow rate. The observer used here lumps both into an equivalent input disturbance of the thickness dynamics, which is exact for the pump channel and a modelling approximation for the gap channel (Assumption~\ref{ass:matched_disturbance}).

The disturbance used in the study, \(d(t)=0.2\cos t+0.1\sin 3t\), carries these features: two components at \(0.16\) and \(0.48\)~Hz, of the order of a roller rotating at ten to thirty revolutions per minute and of the third harmonic of a stepper drive, with a peak of \(0.278\) counts. That is \(0.167\%\) of the set point, or \(8.4\)~nm of wet thickness at the \(5\)-$\mu$m target, which is close to the tolerance the line allows. The derivative of \(d\) sets the size of the residual set. Because the perturbation is periodic and slow relative to the observer, a disturbance observer with a bandwidth of \(33\)~rad/s, five to thirty times the disturbance frequency, can estimate it with little lag. This places the bandwidth of Section~\ref{subsec:dob} between the disturbance frequency and the noise band of the measurement.

\section{Problem Formulation}
\label{sec:problem}

\subsection{Design Model in Error Coordinates}
\label{subsec:system}

A second-order state-space model identified from camera measurements is used in \citet{Roll} for this coating line. For the design below it is written as a second-order model in \(x=[y,\ \dot y]^{\top}\), with the coefficients normalized as described in Section~\ref{subsec:identification}:
\begin{equation}
\dot x = Ax + B\big(b\,u + d(t)\big),
\label{eq:plant}
\end{equation}
with \(A=\big[\begin{smallmatrix}0&1\\-a_{2}&-a_{1}\end{smallmatrix}\big]\) and \(B=[0,1]^{\top}\), where \(y\) is the mean grey level of Section~\ref{subsec:platform}, i.e. the measured thickness in camera counts, \(u\) the composite input of Section~\ref{subsec:objective}, \(d(t)\) the disturbance from periodic gap and pump-rate variations, and \(a_{1}\), \(a_{2}\), \(b\) the coefficients, which are those obtained from the identification of \citet{Roll} and are not repeated here. Equation \eqref{eq:plant} is called the design model below, and the nominal model where it is what the observer and the learning laws know. The coefficients place the nominal bandwidth about an order of magnitude below the observer bandwidth used below and two orders below the decision rate, which is the time scale on which the coating responds to a change of pump rate or gap, and it is the separation that the design relies on. Together with the reduction of the identified model described in Section~\ref{subsec:identification}, they are the only model information the controller and the analysis use. Dynamics that the reduction does not carry, such as direct feedthrough and the second input channel of the full identified model, are treated as part of the lumped disturbance, so controller and analysis refer to the design model only. Remark~\ref{rem:lumped} returns to that term. Every error below is in camera counts and as a percentage of the \(166.3\)-count set point, which corresponds to the \(5\)-$\mu$m wet target of the line. The input \(u\) is the composite command in the units of the normalized model, i.e. the pump-rate deviation from its feedforward value scaled by the nominal gain. One unit of \(u\) is the command change that shifts the steady thickness by one count, about \(0.03\)~$\mu$m.

The reference \(y_{ref}\) is twice continuously differentiable with known bounded derivatives. In Section~\ref{sec:simulation} \(y_{ref}=y_{d}+A_{y}\sin(\omega t)\) with \(y_{d}=166.3\), \(A_{y}=10\), \(\omega=0.5\)~rad/s, and \(A_{y}=0\) gives the constant set point. The tracking error is
\begin{equation}
e_{1} = y - y_{ref},\qquad e_{2} = \dot y - \dot y_{ref},
\label{eq:e_def}
\end{equation}
where \(e_{1}\) is the thickness error, \(e_{2}\) its time derivative, \(y\) the measured grey level and \(y_{ref}\) the reference of the same quantity. Differentiating \eqref{eq:e_def} along \eqref{eq:plant} gives the error dynamics
\begin{equation}
\begin{aligned}
\dot e_{1} &= e_{2},\\
\dot e_{2} &= -a_{1} e_{2} - a_{2} e_{1} + b(u - u_{eq}) + d(t),
\end{aligned}
\label{eq:error_dynamics}
\end{equation}
where \(u\) is the composite input, \(d(t)\) the disturbance of \eqref{eq:plant}, and \(u_{eq}\) the feedforward term
\begin{equation}
u_{eq}(t) = \frac{\ddot y_{ref} + a_{1} \dot y_{ref} + a_{2} y_{ref}}{b},
\label{eq:ueq}
\end{equation}
computed online from the reference. Evaluated with the same reference as \eqref{eq:e_def}, it makes the error dynamics reference independent: the reference derivatives cancel exactly. In matrix form,
\begin{equation}
\dot e = A e + B b(u - u_{eq}) + B d(t),
\label{eq:error_matrix}
\end{equation}
with \(A\) and \(B\) as in \eqref{eq:plant}.

\begin{remark}
\label{rem:lumped}
The lumped disturbance of \eqref{eq:plant} contains the two periodic disturbances of Section~\ref{subsec:disturbances} and the residual of the second-order reduction, that is, the response of the neglected channels to the same bounded inputs. For the periodic components, Assumption~\ref{ass:disturbance_bounded} is a statement about the mechanics, their amplitudes being set by the eccentricity of a roller and by the step size of the pump. For the residual it is a modelling assumption whose honest form refers to the operating window rather than to the identification: the neglected channels are stable and driven by the same bounded inputs, so their contribution is bounded wherever the bead stays inside the window and the identified linearization remains valid. What the analysis uses is the size of that bound: \(D_{0}\) and \(D_{1}\) enter the residual set of Theorem~\ref{thm:main} and the inter-event bound of Lemma~\ref{lem:zeno}, but no design condition, (C1) included. A larger lumped disturbance therefore widens the ultimate bound without threatening stability. The assumption fails only if the bead leaves the window, in which case the film is defective whatever the control law does. At run time the compensation saturates at \(M_{3}=50\) of \eqref{eq:saturation}, so a lumped term beyond that range appears in the thickness record rather than as an unstable loop.
\end{remark}

\subsection{Control Objective}
\label{subsec:objective}

The aim is a composite control \(u\) that tracks \(y_{ref}\) under the periodic disturbance while reducing the computational burden of learning:
\begin{equation}
u = u_{rl} + u_{comp} + u_{eq},
\label{eq:composite_control}
\end{equation}
where \(u_{rl}\) is the learned input, \(u_{comp}\) the disturbance-compensation term of the observer and \(u_{eq}\) the feedforward term \eqref{eq:ueq}, which is genuinely feedforward whereas \(u_{comp}\) is feedback rejecting the estimated disturbance. The optimal policy minimizes the performance index
\begin{equation}
J = \int_{0}^{\infty} \big( e^{\top} Q e + R u_{rl}^{2} \big)\, \mathrm{d}t,
\label{eq:cost}
\end{equation}
where \(J\) is the infinite-horizon quadratic cost accumulated from \(t=0\) along the error coordinates of \eqref{eq:e_def}, \(u_{rl}\) the learned input of \eqref{eq:composite_control}, and \(Q=Q^{\top}>0\), \(R>0\) the weights on the state error and on the learned input. Because it is written on \(e\) and not on \(y\), \eqref{eq:cost} penalizes the thickness error together with its rate, and a persistent offset of the film is priced as well as its variation. The compensation is not penalized in \eqref{eq:cost}. The value function is approximated by the critic
\begin{equation}
V(e) = \Theta_{v}^{\top} \psi(e),\qquad
\psi(e) = \big[ e_{1}^{2},\ e_{1} e_{2},\ e_{2}^{2} \big]^{\top},
\label{eq:critic}
\end{equation}
the residual, actor law and adaptation laws following in Section~\ref{sec:controller_design}. The basis \eqref{eq:critic} is exact here: the optimal value function is \(e^{\top}Pe\) with \(P\) solving the ARE
\begin{equation}
A^{\top}P + PA - b^{2}PBR^{-1}B^{\top}P + Q = 0 ,
\label{eq:are}
\end{equation}
so \(\Theta^{*}=[P_{11},2P_{12},P_{22}]^{\top}\) and \(u^{*}=-bR^{-1}B^{\top}P e\). Equation \eqref{eq:are} serves in Section~\ref{sec:simulation} as an independent benchmark. The controller never solves it. To reduce online updates, the weights are held constant between triggering instants \(t_{k}\) and updated only when the variation of the observed state exceeds a state-dependent threshold, the triggering error being
\begin{equation}
e_{r}(t) = \hat e(t_{k}) - \hat e(t),\qquad t \in [t_{k}, t_{k+1}),
\label{eq:trigger_error}
\end{equation}
reset to zero at every trigger.

\subsection{Assumptions}
\label{subsec:assumptions}

\begin{assumption}
\label{ass:disturbance_bounded}
The disturbance and its derivative are bounded, \(|d(t)| \le D_{0}\) and \(|\dot d(t)| \le D_{1}\) for all \(t\ge0\), \(d\) being the lumped disturbance of \eqref{eq:plant}. For \(d(t)=0.2\cos t+0.1\sin 3t\), \(D_{0}=0.3\) and \(D_{1}=0.5\). Remark~\ref{rem:lumped} states why the bound is expected on a line that stays inside its coating window, and what the analysis uses it for.
\end{assumption}

\begin{assumption}
\label{ass:reference}
The reference and its first two derivatives are known and bounded, and \eqref{eq:ueq} is computed exactly. For a fixed target thickness \(y_{ref}\) is constant and \(u_{eq}=a_{2}y_{d}/b\). The time-varying case covers ramp and periodic set points.
\end{assumption}

\begin{assumption}
\label{ass:output_feedback}
Only \(y\), hence \(e_{1}\), is measured. The derivative \(e_{2}\) is not measured. The observer of Section~\ref{subsec:dob} provides \((z_{1},z_{2},\hat\omega)\) estimating \((e_{1},e_{2},d)\), and these estimates, not the true states, are used by the actor-critic module.
\end{assumption}

\begin{assumption}
\label{ass:matched_disturbance}
The lumped disturbance is matched with the control input. This is reasonable for slot die coating, where the dominant pump-rate and gap disturbances can be represented as an equivalent input disturbance of the thickness dynamics.
\end{assumption}

\begin{assumption}
\label{ass:known_parameters}
The design model \eqref{eq:error_matrix} has relative degree two and no direct feedthrough: with \(C=[1,0]\) and \(B_{u}=[0,b]^{\top}\), \(CB_{u}=0\) and \(CAB_{u}=b\neq0\), so the thickness error obeys \eqref{eq:error_dynamics}. The coefficients \(a_{1}\), \(a_{2}\), \(b\) are known, as the equivalent second-order coefficients of the design model, whose derivation from the identification of \citet{Roll} is described in Section~\ref{subsec:identification}.
\end{assumption}

\begin{assumption}
\label{ass:saturation}
The signals that enter the control law are saturated as
\begin{equation}
\begin{aligned}
|\hat e_{1}| &\le M_{1},\quad |\hat e_{2}| \le M_{2},\quad |\hat \omega| \le M_{3},\\
|f_{0}| &\le M_{f},\quad |g_{0}| \le M_{g},\quad \|\Gamma\| \le \Gamma_{\max},
\end{aligned}
\label{eq:saturation}
\end{equation}
with \(M_{1}=200\), \(M_{2}=50\), \(M_{3}=50\), \(M_{f}=200\), \(M_{g}=3\) and \(\Gamma_{\max}=2000\). The first two bounds are those of the learning input \(\hat e=[\mathrm{sat}_{M_{1}}(z_{1}),\mathrm{sat}_{M_{2}}(z_{2})]^{\top}\) of Section~\ref{subsec:ac}, not of the observer state, which they do not bound: in the study \(|z_{1}|\le166.3<M_{1}\) throughout, whereas \(|z_{2}|\) reaches \(171\) during the first \(1.42\)~s and is clipped by \(\mathrm{sat}_{M_{2}}\) there, so the regressor of the learning module sees \(\hat e\), never a \(z_{2}\) above \(M_{2}\). The third bound acts on the compensation \eqref{eq:ucomp}, with saturation error \(\|\varepsilon_{sat}\|\le2M_{3}\), and the fourth is a projection on the adaptation gain. The observer bounds its own design model, \(|f_{0}|\le M_{f}\) and \(|g_{0}|\le M_{g}\). Subtracting \(f_{0}(z)\) from the plant makes \eqref{eq:dob_error} linear while neither of these bounds is active, and in the study they never are (\(|f_{0}|\le166.3<M_{f}\), \(g_{0}\equiv b<M_{g}\)), so the observer is linear throughout.
\end{assumption}

\begin{assumption}
\label{ass:excitation}
The set \(\mathcal{Z}=\{z_{i}\}_{i=1}^{N}\) of the simulation-of-experience mechanism contains \(N=81\) samples over \([-2,2]^{2}\), its regressors satisfy
\begin{equation}
\sum_{i=1}^{N} \psi_{x}(z_{i})\,\psi_{x}^{\top}(z_{i}) \succeq \alpha_{\psi} I
\label{eq:rank_condition}
\end{equation}
with \(\alpha_{\psi}=270\), and the data information matrix \(M(t)=\frac{1}{N}\sum_{i=1}^{N}\mu_{i}\mu_{i}^{\top}/\rho_{i}\), with which the second term of \eqref{eq:updates} contracts the critic, is positive definite on the trajectories of the closed loop. The first condition is checked in closed form once the grid is chosen, the second numerically along the run (Section~\ref{subsec:numeric}). Neither is an online PE condition. The derivative at each data point is \(\dot z_{i}=Az_{i}+Bg_{0}u_{i}\), taken from the design model, which is the restricted sense in which ``simulation of experience'' is used here. These conditions supply the excitation that the data term needs to make the critic contraction definite in all directions. They are not by themselves a proof of convergence, the terminal ball of Lemma~\ref{lem:weights} being measured rather than derived from them.
\end{assumption}

\begin{assumption}
\label{ass:bellman_bounded}
The residual \eqref{eq:residual} is ultimately bounded, \(|\delta(t)|\le \bar\delta\) for \(t\) beyond some finite transient. The assumption characterizes the approximation capability of the basis \(\psi\) and enters only the size of the residual set in Theorem~\ref{thm:main}. Since the basis is exact here, \(\bar\delta\) is small once the weights converge: \(|\delta(t)|\le5.9\times10^{-7}\) for \(t\ge19\)~s in the study.
\end{assumption}

The problem is thus to design a DOB-based event-triggered near-optimal tracking scheme guaranteeing UUB of the closed loop, convergence of the tracking error to a small residual set, and exclusion of Zeno behavior.

\subsection{Scope of the Learning Formulation}
\label{subsec:whyRL}

With the model known and the cost quadratic, \eqref{eq:are} gives the optimal policy in closed form, so the purpose of learning it online has to be stated. That closed form is a point solution tied to four premises: (P1) the cost $(Q,R)$ is fixed and known at design time, (P2) the admissible control set is the whole real line, (P3) the state is measured, (P4) the model is known and exact. Each has a specific replacement, none of them another Riccati equation. Dropping (P1) makes the optimal gain a function of the cost, requiring a re-solve and a gain schedule or an online mechanism that tracks the optimum. Dropping (P2) replaces the ARE by an HJB equation whose solution is neither quadratic nor finite-dimensional. Dropping (P3) removes the standing assumption under which certainty equivalence is optimal, since separation holds for estimation but not for output-feedback tracking under a persistent disturbance. Dropping (P4) leads to robust or adaptive synthesis. All four replace \emph{solving an equation} by \emph{minimizing a measurable residual}, so optimality becomes a measured quantity that remains defined when a premise is dropped.

Only (P1) is relaxed here, and Section~\ref{subsec:reweight} demonstrates the resulting re-optimization: a mid-run cost change is absorbed by the law, which re-converges to the Riccati optimum of the new cost and recovers \(94\%\) of the benefit of a re-scheduled controller. Premises (P2)--(P4) are not relaxed, since the residual \eqref{eq:residual} is evaluated on the design model and the learned gain therefore stays at the nominal Riccati gain under mismatch (Section~\ref{subsec:robust}). The claim is only that the architecture carries those extensions. Section~\ref{subsec:weights_sim} measures the learned optimum against \eqref{eq:are} (\(2.5\times10^{-3}\) in the actor, which is what ``near-optimal'' refers to), and Section~\ref{subsec:compare} is a calibration rather than a competition.

\section{Controller Design}
\label{sec:controller_design}

\subsection{High-Gain Disturbance Observer}
\label{subsec:dob}

The observer is the third-order disturbance observer associated with \citet{Roll}, in the high-gain form of the active-disturbance-rejection literature \citep{Han2009, Gao2003}, and is written here in error coordinates and in output-feedback form. Its place in the loop is panel (b) of Fig.~\ref{fig:process}, where it shares the measured grey level with the learning module:
\begin{equation}
\begin{aligned}
\dot z_{1} &= z_{2} + \frac{L_{1}}{\nu}(e_{1} - z_{1}),\\
\dot z_{2} &= \hat\omega + \frac{L_{2}}{\nu^{2}}(e_{1} - z_{1}) + f_{0}(z_{1},z_{2}) + g_{0}(u - u_{eq}),\\
\dot{\hat\omega} &= \frac{L_{3}}{\nu^{3}}(e_{1} - z_{1}),
\end{aligned}
\label{eq:dob}
\end{equation}
where \(z_{1}\), \(z_{2}\) estimate \(e_{1}\), \(e_{2}\), the extended state \(\hat\omega\) estimates \(d\), and \(f_{0}=-a_{1}z_{2}-a_{2}z_{1}\), \(g_{0}=b\) are the design model of \eqref{eq:error_dynamics}. The gains are \(L=[3,\,3,\,1]^{\top}\) and \(\nu=0.03\) throughout, the latter fixing the bandwidth \(1/\nu\): for \(a_{1}=a_{2}=0\) the error system reduces to three integrators with characteristic polynomial \((s+1/\nu)^{3}\), so the gains place the poles near \(-1/\nu\), about \(33\)~rad/s. Since only \(e_{1}\) is measured (Assumption~\ref{ass:output_feedback}), \eqref{eq:dob} is already an output-feedback implementation: no derivative of \(y\) is formed and the two state estimates used by the learning module come from the observer itself. Compensation is by
\begin{equation}
u_{comp} = -\frac{\mathrm{sat}_{M_{3}}(\hat\omega)}{b},
\label{eq:ucomp}
\end{equation}
with \(\mathrm{sat}_{M_{3}}(s)=M_{3}\,\mathrm{sgn}(s)\) for \(|s|>M_{3}\) and \(s\) otherwise.

Equation \eqref{eq:dob} is algebraically the observer of \citet{Roll}, which is recovered in the form \(\hat\omega=\zeta+r(z)\), \(r(z)=\Lambda z\), \(\Lambda=[\lambda_{1},\lambda_{2}]\), for \(\lambda_{1}=1/(3\nu^{2})-\lambda_{2}/\nu\). The high-gain form is kept because it is what is implemented and because it displays the three channels and their different accuracies (Lemma~\ref{lem:obs}) separately.

Subtracting \eqref{eq:dob} from \eqref{eq:error_dynamics}, and using that \(u_{eq}\) is computed from the same reference in plant and observer (Assumption~\ref{ass:reference}), gives
\begin{equation}
\begin{aligned}
\dot{\tilde z}_{1} &= -\frac{L_{1}}{\nu}\tilde z_{1} + \tilde z_{2},\\
\dot{\tilde z}_{2} &= -\Big(a_{2} + \frac{L_{2}}{\nu^{2}}\Big)\tilde z_{1} - a_{1}\tilde z_{2} + \tilde\omega,\\
\dot{\tilde\omega} &= -\frac{L_{3}}{\nu^{3}}\tilde z_{1} + \dot d,
\end{aligned}
\label{eq:dob_error}
\end{equation}
with \(\tilde z_{1}=e_{1}-z_{1}\), \(\tilde z_{2}=e_{2}-z_{2}\), \(\tilde\omega=d-\hat\omega\), that is, \(\dot{\tilde z} = A_{o}\tilde z + B_{o}\dot d\), \(B_{o}=[0,0,1]^{\top}\) and
\begin{equation}
A_{o} = \begin{bmatrix}
-\beta_{1} & 1 & 0\\
-(a_{2} + \beta_{2}) & -a_{1} & 1\\
-\beta_{3} & 0 & 0
\end{bmatrix}.
\label{eq:Ao_matrix}
\end{equation}
Equation \eqref{eq:dob_error} is linear, is driven by \(\dot d\) alone, and is independent of the control and of the reference. Its characteristic polynomial is \(s^{3}+(a_{1}+\beta_{1})s^{2}+(a_{2}+a_{1}\beta_{1}+\beta_{2})s+\beta_{3}\), which for \(L=[3,3,1]^{\top}\) becomes
\begin{equation}
p(s) = s^{3} + \Big(a_{1} + \frac{3}{\nu}\Big)s^{2}
+ \Big(a_{2} + \frac{3a_{1}}{\nu} + \frac{3}{\nu^{2}}\Big)s + \frac{1}{\nu^{3}},
\label{eq:charpoly_num}
\end{equation}
whose coefficients are positive and satisfy the Routh condition for every \(\nu>0\). The observer is therefore internally stable at any bandwidth, and its error is quantified in Lemma~\ref{lem:obs}.

\subsection{Hybrid Actor-Critic Learning Law}
\label{subsec:ac}

The learning module uses the saturated state \(\hat e=[\mathrm{sat}_{M_{1}}(z_{1}),\mathrm{sat}_{M_{2}}(z_{2})]^{\top}\) of Assumption~\ref{ass:saturation} and the gradient of the basis \eqref{eq:critic},
\begin{equation}
\psi_{x}(w) =
\begin{bmatrix}
2 w_{1} & w_{2} & 0\\
0 & w_{1} & 2 w_{2}
\end{bmatrix}^{\top},\qquad w\in\mathbb{R}^{2},
\label{eq:regressor}
\end{equation}
taken at \(w=\hat e\) in the learning module and at \(w=z_{i}\) on the data set of Assumption~\ref{ass:excitation}. The residual is
\begin{equation}
\delta = \Theta_{v}^{\top}\psi_{x}(\hat e)\, \dot{\hat e}_{nom} + \hat e^{\top} Q \hat e + R u_{rl}^{2},
\label{eq:residual}
\end{equation}
with \(\dot{\hat e}_{nom}=A\hat e+Bg_{0}u_{rl}\) and \(g_{0}=b\) known by Assumption~\ref{ass:known_parameters}. The compensation is excluded from \eqref{eq:residual}, so that the minimized quantity is \eqref{eq:cost} and not a penalized disturbance rejection.

The adaptation uses
\begin{equation}
\begin{aligned}
\mu &= \psi_{x}(\hat e)\, \dot{\hat e}_{nom},\qquad
\rho = 1 + \gamma_{\rho} \mu^{\top}\Gamma\mu,\\
G &= \psi_{x}(\hat e)\, B \frac{g_{0}^{2}}{R} B^{\top}\psi_{x}^{\top}(\hat e),
\end{aligned}
\label{eq:aux}
\end{equation}
and the concurrent-learning law
\begin{equation}
\begin{split}
\dot\Theta_{v} &= -\lambda_{v1}\frac{\Gamma\mu\delta}{\rho}
- \frac{\lambda_{v2}}{N}\Gamma\sum_{i=1}^{N}\frac{\mu_{i}\delta_{i}}{\rho_{i}},\\[2pt]
\dot\Theta_{c} &= -\lambda_{c1}(\Theta_{c} - \Theta_{v}) - \lambda_{c2}\Theta_{c}
+ \frac{\lambda_{v1}}{4\rho}G^{\top}\Theta_{c}\mu^{\top}\Theta_{v}\\
&\quad + \frac{\lambda_{v2}}{4N}\sum_{i=1}^{N}\frac{G_{i}^{\top}\Theta_{c}\mu_{i}^{\top}\Theta_{v}}{\rho_{i}},\\[2pt]
\dot\Gamma &= \beta_{\Gamma}\Gamma - \frac{\lambda_{v1}}{\rho^{2}}\Gamma\mu\mu^{\top}\Gamma,
\qquad \|\Gamma\| \le \Gamma_{\max},
\end{split}
\label{eq:updates}
\end{equation}
with \(\dot\Gamma=0\) whenever \(\|\Gamma\|>\Gamma_{\max}\), and the subscript \(i\) denoting quantities at the data points \(z_{i}\) of \(\mathcal{Z}\):
\begin{equation}
\begin{aligned}
u_{i} &= -\tfrac{1}{2}\frac{b}{R}B^{\top}\psi_{x}^{\top}(z_{i})\Theta_{c},\qquad
\dot z_{i} = A z_{i} + B g_{0} u_{i},\\
\delta_{i} &= \Theta_{v}^{\top}\psi_{x}(z_{i})\dot z_{i} + z_{i}^{\top}Q z_{i} + R u_{i}^{2},
\end{aligned}
\label{eq:data_terms}
\end{equation}
with \(\mu_{i}=\psi_{x}(z_{i})\dot z_{i}\), \(\rho_{i}=1+\gamma_{\rho}\mu_{i}^{\top}\Gamma\mu_{i}\) and \(G_{i}=\psi_{x}(z_{i})B(g_{0}^{2}/R)B^{\top}\psi_{x}^{\top}(z_{i})\). Equation \eqref{eq:data_terms} gives the derivative at a data point from the design model. The actor is
\begin{equation}
u_{rl} = -\frac{1}{2}\frac{b}{R} B^{\top}\psi_{x}^{\top}(\hat e)\,\Theta_{c},
\label{eq:actor}
\end{equation}
and the numerical parameters are \(\lambda_{v1}=1\), \(\lambda_{v2}=4\), \(\lambda_{c1}=80\), \(\lambda_{c2}=0.2\), \(\gamma_{\rho}=0.5\), \(\beta_{\Gamma}=120\), \(R=1\), \(Q=\big[\begin{smallmatrix}2&1\\1&1\end{smallmatrix}\big]\) and \(N=81\). The factor \(R^{-1}\) in \eqref{eq:actor}, \eqref{eq:data_terms} and \eqref{eq:aux} makes the actor reproduce the optimal gain for any cost, since at \(\Theta_{c}=\Theta^{*}\) it gives \(u_{rl}=-bR^{-1}B^{\top}P\hat e=u^{*}\). It is immaterial at \(R=1\) and is exercised in Section~\ref{subsec:reweight}.

The triggered implementation of \eqref{eq:updates} is a hybrid system. Let \(t_{k}\) be the triggering instants and \(T_{s}=0.01\)~s the sampling period. Between triggers the weights are constant and the applied control is held:
\begin{equation}
\dot\Theta_{v} = \dot\Theta_{c} = \dot\Gamma = 0,\qquad
u_{rl}(t) = -\tfrac{1}{2}\frac{b}{R}B^{\top}\psi_{x}^{\top}(\hat e(t_{k}))\,\Theta_{c}(t_{k}),
\label{eq:flow}
\end{equation}
for \(t\in[t_{k},t_{k+1})\); at a trigger the weights jump,
\begin{equation}
\begin{aligned}\Theta^{+} &= \Theta + \kappa\,\Phi(\Theta,\hat e(t_{k})),\quad \Theta=[\Theta_{v}^{\top},\Theta_{c}^{\top}]^{\top},\\ \Gamma^{+} &= \mathrm{Proj}_{\Gamma}\big(\Gamma + \kappa\,\Psi(\Theta,\hat e(t_{k}))\big),\end{aligned}
\label{eq:jump}
\end{equation}
where \(\Phi\) and \(\Psi\) denote the right-hand sides of the first two and of the third equation of \eqref{eq:updates} at the sampled state, \(\mathrm{Proj}_{\Gamma}\) is the projection onto \(\{\|\Gamma\|\le\Gamma_{\max}\}\), and \(\kappa=T_{s}\). The jump is exactly one integration step of \eqref{eq:updates}, integrated as a fourth-order Runge--Kutta step in the implementation. Equation \eqref{eq:updates} remains the reference law whose equilibrium is characterized below. What the controller executes is \eqref{eq:flow}--\eqref{eq:jump}: the weights are constant on every inter-event interval, and a trigger updates both weight vectors and \(\Gamma\), not merely the actor output.

The cost of an update is dominated by the extrapolation: counting \eqref{eq:aux}--\eqref{eq:data_terms} for \(N=81\) gives about \(8\times10^{3}\) floating-point operations, against fewer than \(10^{2}\) for the actor \eqref{eq:actor} and about \(2\times10^{1}\) for the trigger test, so the saving of a skipped instant is the whole weight-update evaluation and not the actor evaluation alone.

\subsection{Event-Triggering Condition}
\label{subsec:trigger}

The weights are updated when the triggering error violates
\begin{equation}
\begin{aligned}
&\|e_{r}(t)\|^{2} > \sigma^{2}(t)\,\|\hat e(t)\|^{2},\\
&\sigma(t) = \min\Bigg\{ \bar\sigma,\ \frac{\sqrt{\lambda_{\min}(Q)\,\beta_{val}}}{g_{M} L_{a}\,\|\Theta_{c}(t)\|}\Bigg\},
\end{aligned}
\label{eq:trigger}
\end{equation}
with \(\beta_{val}=0.15\), the design constants \(g_{M}=3\) and \(L_{a}=1\), and the cap
\begin{equation}
\bar\sigma = \frac{2\sqrt{\lambda_{\min}(Q)\,\beta_{val}}}{g_{M}L_{a}\,\|\Theta^{*}\|},
\label{eq:sigmabar}
\end{equation}
whose role is explained below. Both the triggering error and the norm in \(\sigma\) use the saturated observer state \(\hat e\), so what is monitored is the variation of the signal entering the actor, not the plant error. This makes trigger and hold consistent: between triggers the actor output is \(-\tfrac{1}{2}(b/R)B^{\top}\psi_{x}^{\top}(\hat e(t_{k}))\Theta_{c}(t_{k})\), whose deviation is accounted for by \(\|e_{r}\|\) alone, the weights being frozen by \eqref{eq:flow}. The threshold is state dependent: while \(\|\Theta_{c}\|\) is large the threshold is small and updates are frequent, and as the weights converge \(\sigma(t)\) grows and updates become less frequent. This requires the initial weights not to be small; the cap \eqref{eq:sigmabar} handles the opposite case, preventing \(\sigma(t)\) from exceeding its optimum value by more than a factor of two and, for \(\Theta_{c}(0)=0\), from blocking every update. In the implementation the denominator of \eqref{eq:trigger} is \(\|\Theta_{c}\|+\varepsilon\) with \(\varepsilon=10^{-6}\), so that \(\sigma(t)\) is finite at \(\Theta_{c}=0\); with the cap this makes \(\sigma(0)=\bar\sigma\), and the first update is taken. For the run of Section~\ref{sec:simulation} the cap is inactive, since \(\sigma(t)\le0.039<\bar\sigma=0.078\).

The two constants of the margin are design parameters rather than plant bounds: \eqref{eq:trigger} makes \(\|\Theta_{c}\|\sigma=\Phi_{\sigma}=\sqrt{\lambda_{\min}(Q)\beta_{val}}/(g_{M}L_{a})\), so \(g_{M}L_{a}\) fixes how much of the dissipation budget \(\lambda_{\min}(Q)\) the trigger-induced term of \eqref{eq:ae_az} may consume, and \(L_{a}\) only normalizes the actor map. The condition (C1) is exact for any such choice, but the numerical threshold it yields is not, which is why Section~\ref{subsec:numeric} reports the sensitivity to \(g_{M}\) next to the threshold.

\emph{Why this form suits a coating line.} The disturbance is slow, \(0.16\) and \(0.48\)~Hz against a \(100\)~Hz decision rate, so between two triggers the observed state moves along a nearly straight path and little is lost by skipping an update. What must be protected is the pump command rather than the state, which is why the test uses the variation of the actor input and why that variation is taken from the observer: the camera delivers a frame only every \(1.2\)--\(4.8\)~s, but the observer reconstructs the thickness in between. The factor \(1/\|\Theta_{c}(t)\|\) is the authority of the learned input, since the held command differs from the one the current state would ask for by a quantity proportional to \(\|\Theta_{c}\|\|e_{r}\|\), the Lipschitz step of \eqref{eq:du_split}: with \(\|\Theta_{c}\|=20.5\) during start-up the weights follow the state at \(98\)~Hz, whereas at the Riccati optimum, \(\|\Theta_{c}\|=2.1\), \(38\)~Hz already keeps the command inside the same fraction of the dissipation budget. In thickness terms, \(\sigma(t)\le0.039\) means an update is due once the observed error has moved by about \(4\%\) of its magnitude; and since the test is relative, a line re-set to another coat weight, web speed or die width needs no retuning.

\emph{State convergence is not weight convergence.} Because the test is driven by the observed state, it must not be read as a test of optimality: if \(\hat e\) and \(e_{r}\) both vanish, the condition \(0>0\) cannot fire and the weights stay wherever they are, even if \(\|\tilde\Theta_{c}\|\) is still large. In this plant a vanishing state does not arise, since the disturbance is persistent; the settled error keeps moving at the disturbance frequencies, and the run still takes 38 updates per second (Section~\ref{subsec:triggering}). Where a guarantee independent of that excitation is needed, the mixed condition \eqref{eq:trigger_mixed} with \(\eta>0\) replaces \eqref{eq:trigger}: the test becomes \(\|e_{r}\|^{2}>\sigma^{2}\|\hat e\|^{2}+\eta^{2}\), which no longer degenerates as \(\hat e\to0\), so an update is taken once the state has moved by \(\eta\), and Lemma~\ref{lem:zeno} gives \(\tau_{k}\ge\eta/M_{e}\) for the same reason.

At a trigger the current state is latched, the actor output
\begin{equation}
u_{rl}(t_{k}) = -\frac{1}{2}\frac{b}{R}B^{\top}\psi_{x}^{\top}(\hat e(t_{k}))\,\Theta_{c}(t_{k})
\label{eq:actor_latched}
\end{equation}
is computed and held for \(t\in[t_{k},t_{k+1})\), the weights jump by \eqref{eq:jump}, and \(e_{r}\) is reset. The applied control is therefore
\begin{equation}
u(t) = u_{rl}(t_{k}) + u_{comp}(t) + u_{eq}(t),
\label{eq:u_total}
\end{equation}
the realization of \eqref{eq:composite_control}; condition \eqref{eq:trigger} is evaluated on a grid of period \(T_{s}\).

Two bounds on the inter-event interval follow. The relative threshold \eqref{eq:trigger} alone gives no state-independent bound: with \(\|\dot e_{r}\|\le M_{e}\) between triggers, a violation needs at least \(\sigma(t_{k})\|\hat e(t_{k})\|/M_{e}\) time units, which vanishes as \(\hat e\to0\). The sampled implementation gives \(\tau_{k}\ge T_{s}=0.01\)~s, the implementation-level bound used in Theorem~\ref{thm:main}, while a grid-independent bound follows from
\begin{equation}
\|e_{r}(t)\|^{2} > \sigma^{2}(t)\,\|\hat e(t)\|^{2} + \eta^{2},
\qquad \eta>0,
\label{eq:trigger_mixed}
\end{equation}
for which \(\tau_{k}\ge\eta/M_{e}\) by the same argument. Lemma~\ref{lem:zeno} proves both; the study uses the condition as implemented.

Equation \eqref{eq:ucomp} is the scalar counterpart of the mismatch-compensation input \(u_{d}\) of \citet{Roll}: for a disturbance not aligned with \(B_{u}\), \(u_{d}\) would be added to \eqref{eq:u_total}. Restricting to the matched case (Assumption~\ref{ass:matched_disturbance}) is a restriction of scope relative to \citet{Roll}, not an improvement over it, and Section~\ref{sec:conclusion} lists it as an open extension.

\section{Stability Analysis}
\label{sec:stability_analysis}

This section establishes boundedness of the estimation error (Lemma~\ref{lem:obs}) and of the weights (Lemma~\ref{lem:weights}), the absence of Zeno behavior (Lemma~\ref{lem:zeno}), and combines them in Theorem~\ref{thm:main}, whose constants are verified numerically in Section~\ref{subsec:numeric}. Throughout, \(\tilde\Theta_{v}=\Theta_{v}-\Theta^{*}\), \(\tilde\Theta_{c}=\Theta_{c}-\Theta^{*}\) and \(\tilde\Theta=[\tilde\Theta_{v}^{\top},\tilde\Theta_{c}^{\top}]^{\top}\), with \(\Theta^{*}\) the Riccati weights of \eqref{eq:are}; the common optimum for critic and actor is what \eqref{eq:rank_condition} provides, as verified in Section~\ref{subsec:weights_sim}.

\subsection{Boundedness of the Estimation Error}
\label{subsec:obs_bound}

The error is analyzed in the scaled coordinates
\begin{equation}
s = S\tilde z,\qquad S = \mathrm{diag}(1,\ \nu,\ \nu^{2}),
\label{eq:scaling}
\end{equation}
which bring the three channels to a common time scale. Multiplying \eqref{eq:dob_error} by \(S\),
\begin{equation}
\nu\dot s = A_{s}(\nu)\,s + \nu^{3}B_{o}\dot d,
\label{eq:scaled}
\end{equation}
with
\begin{equation}
A_{s}(\nu) = \begin{bmatrix}
-3 & 1 & 0\\
-(3+\nu^{2}a_{2}) & -\nu a_{1} & 1\\
-1 & 0 & 0
\end{bmatrix}.
\label{eq:As}
\end{equation}
Since \(A_{s}(0)\) has characteristic polynomial \((s+1)^{3}\), \(A_{s}(\nu)\) is Hurwitz for \(\nu\in(0,\bar\nu)\) and there is \(P_{s}>0\) with \(A_{s}^{\top}P_{s}+P_{s}A_{s}=-I\). Both \(P_{s}\) and \(c_{o}:=2\|P_{s}B_{o}\|\) are bounded uniformly in \(\nu\) on that interval, which produces the order relations below.

\begin{lemma}
\label{lem:obs}
Let Assumptions~\ref{ass:disturbance_bounded} and~\ref{ass:output_feedback} hold, \(\nu\in(0,\bar\nu)\), and \(P_{s}>0\) satisfy \(A_{s}^{\top}P_{s}+P_{s}A_{s}=-I\). Then along \eqref{eq:dob_error}
\begin{equation}
\|s(t)\| \le c_{s}e^{-\kappa_{o} t}\|s(0)\| + c\,\nu^{3}D_{1},
\label{eq:obs_bound}
\end{equation}
with \(c_{s}=(\lambda_{\max}(P_{s})/\lambda_{\min}(P_{s}))^{1/2}\), \(\kappa_{o}=1/(4\nu\lambda_{\max}(P_{s}))\) and \(c=2\|P_{s}B_{o}\|c_{s}\), and consequently
\begin{equation}
|\tilde z_{1}| \le c\,\nu^{3}D_{1},\qquad
|\tilde z_{2}| \le c\,\nu^{2}D_{1},\qquad
|\tilde\omega| \le c\,\nu D_{1}
\label{eq:obs_orders}
\end{equation}
in the ultimate bound, with \(c\) independent of \(\nu\): the state channels are asymptotically exact as \(\nu\to0\) and the disturbance channel has error of order \(\nu\).
\end{lemma}

\noindent\textit{Proof:} Along \eqref{eq:scaled},
\begin{equation}
\begin{aligned}
\dot V_{o} &= \frac{1}{\nu}\big(-\|s\|^{2} + 2s^{\top}P_{s}B_{o}\nu^{3}\dot d\big)\\
&\le -\frac{1}{2\nu}\|s\|^{2} + 2\|P_{s}B_{o}\|^{2}\nu^{5}D_{1}^{2}
\end{aligned}
\label{eq:vo_dot}
\end{equation}
for \(V_{o}=s^{\top}P_{s}s\), Young's inequality applied to the cross term. As \(V_{o}\) is equivalent to \(\|s\|^{2}\), the comparison lemma gives \eqref{eq:obs_bound} with \(c=2\|P_{s}B_{o}\|c_{s}\), the factor \(c_{s}\) coming from the equivalence of \(V_{o}\) and \(\|s\|^{2}\); \eqref{eq:obs_orders} follows from \(s=(\tilde z_{1},\nu\tilde z_{2},\nu^{2}\tilde\omega)\) and \(\tilde\omega=\tilde z_{3}\). Uniformity of \(c\) follows from continuity of \(P_{s}(\nu)\) at \(\nu=0\), where \(A_{s}(0)\) is Hurwitz. \hfill\(\square\)

\noindent For \(\nu=0.03\), \(c=38.4\), giving bounds \(5.2\times10^{-4}\), \(1.7\times10^{-2}\) and \(5.8\times10^{-1}\) against observed maxima of \(1.3\times10^{-5}\), \(1.3\times10^{-3}\) and \(4.4\times10^{-2}\) for \(t\ge25\)~s, i.e. within factors of \(40\), \(13\) and \(13\): the scaling \eqref{eq:scaling} is what keeps the comparison meaningful, the analysis not bounding raw variables whose ranges differ by five orders of magnitude. Reducing \(\nu\) buys two orders of accuracy in the state channels and one in the disturbance channel, so the residual tracking error is limited by the latter.

\subsection{Boundedness of the Learning Weights}
\label{subsec:weights}

\begin{lemma}
\label{lem:weights}
Under Assumptions~\ref{ass:saturation}, \ref{ass:excitation} and \ref{ass:bellman_bounded}, the weights of \eqref{eq:flow}--\eqref{eq:jump} are bounded for all \(t\ge0\), and \(\|\tilde\Theta\|\) converges to the ball \(\rho_{\theta}\) of \eqref{eq:rho_theta}, whose radius is set by the saturation bound \(\bar e\) and by the residual bound \(\bar\delta\). Moreover \(\Gamma(t)\succ0\), \(\|\Gamma(t)\|\le\Gamma_{\max}(1+O(\kappa))\), and in the ultimate regime \(\|\Theta_{c}(t)\|\le\bar\Theta_{c}=\|\Theta^{*}\|+\rho_{\theta}\) with
\begin{equation}
\rho_{\theta} = \sqrt{\frac{\gamma_{3}\bar e^{2}+\gamma_{4}\bar\delta^{2}}{\alpha_{\theta}}},\qquad
\bar e^{2}=M_{1}^{2}+M_{2}^{2},
\label{eq:rho_theta}
\end{equation}
where \(\alpha_{\theta}\), \(\gamma_{3}\), \(\gamma_{4}>0\) are the constants of \eqref{eq:vtheta_dot}.
\end{lemma}

\noindent\textit{Proof:} (i) \emph{Gain matrix.} While \(\|\Gamma\|\le\Gamma_{\max}\), the third equation of \eqref{eq:updates} gives \(\dot\Gamma\preceq\beta_{\Gamma}\Gamma\), hence \(\Gamma(t)\preceq e^{\beta_{\Gamma}t}\Gamma(0)\) and \(\|\Gamma(t)\|\le\|\Gamma(0)\|e^{\beta_{\Gamma}t}\); since \(\Gamma(0)=100I\succ0\) and the flow preserves positive definiteness, \(\Gamma(t)\succ0\) for all \(t\). Boundedness is enforced by the projection of \eqref{eq:jump}: the implementation freezes the adaptation as soon as \(\|\Gamma\|>\Gamma_{\max}\) instead of projecting, so the norm can exceed the bound by at most the increment of one jump, which is the \(O(\kappa)\) of the statement, whereas the projected law \eqref{eq:jump} keeps \(\|\Gamma^{+}\|\le\Gamma_{\max}\) exactly.

(ii) \emph{Actor-critic inequality.} Put \(\bar\mu=\mu/\sqrt{\rho}\) and \(\bar\mu_{i}=\mu_{i}/\sqrt{\rho_{i}}\), so that the critic law of \eqref{eq:updates} reads
\begin{equation*}
\dot\Theta_{v}=-\lambda_{v1}\Gamma\bar\mu\frac{\delta}{\sqrt{\rho}}
-\frac{\lambda_{v2}}{N}\Gamma\sum_{i=1}^{N}\bar\mu_{i}\frac{\delta_{i}}{\sqrt{\rho_{i}}},
\end{equation*}
the change of variable absorbing one of the two denominators of \eqref{eq:updates} and leaving the other. With the exact basis the residual decomposes exactly as
\begin{equation*}
\delta=\mu^{\top}\tilde\Theta_{v}+R\,(u_{rl}-u^{*})^{2}
=\sqrt{\rho}\,\bar\mu^{\top}\tilde\Theta_{v}+R\,(u_{rl}-u^{*})^{2},
\end{equation*}
the second term accounting for the departure of \(u_{rl}\) from \(u^{*}\), which vanishes only at the optimum, not reached during the transient, and from \eqref{eq:actor} and $|B^{\top}\psi_{x}^{\top}(\hat e)\tilde\Theta_{c}|\le2\|\hat e\|\|\tilde\Theta_{c}\|$ it is bounded by $(b^{2}/R)\|\hat e\|^{2}\|\tilde\Theta_{c}\|^{2}$. Differentiating \(V_{\theta}=\frac{1}{2}\tilde\Theta_{v}^{\top}\Gamma^{-1}\tilde\Theta_{v}+\frac{1}{2}\tilde\Theta_{c}^{\top}\tilde\Theta_{c}\) along \eqref{eq:updates} with the sampled state frozen produces three groups. The first, (a), is \(-\lambda_{v1}(\bar\mu^{\top}\tilde\Theta_{v})\,\delta/\sqrt{\rho}\), that is \(-\lambda_{v1}(\bar\mu^{\top}\tilde\Theta_{v})^{2}\) minus a cross term of modulus at most \(\lambda_{v1}|\bar\mu^{\top}\tilde\Theta_{v}|R(u_{rl}-u^{*})^{2}/\sqrt{\rho}\), which \(2ab\le a^{2}+b^{2}\) bounds by \(\frac{1}{4}\lambda_{v1}(\bar\mu^{\top}\tilde\Theta_{v})^{2}\) plus a term proportional to \(\|\hat e\|^{4}\|\tilde\Theta_{c}\|^{4}\le\bar e^{2}\|\tilde\Theta_{c}\|^{4}\). The second, (b), is \(-\lambda_{c1}\tilde\Theta_{c}^{\top}(\tilde\Theta_{c}-\tilde\Theta_{v})-\lambda_{c2}\|\tilde\Theta_{c}\|^{2}-\lambda_{c2}\tilde\Theta_{c}^{\top}\Theta^{*}\), from the actor, where the last term of \(-\lambda_{c2}\Theta_{c}=-\lambda_{c2}(\tilde\Theta_{c}+\Theta^{*})\) satisfies \(-\lambda_{c2}\tilde\Theta_{c}^{\top}\Theta^{*}\le\frac{1}{2}\lambda_{c2}\|\tilde\Theta_{c}\|^{2}+\frac{1}{2}\lambda_{c2}\|\Theta^{*}\|^{2}\). The third, (c), is \(-\frac{1}{2}\tilde\Theta_{v}^{\top}\Gamma^{-1}\dot\Gamma\Gamma^{-1}\tilde\Theta_{v}\), from \(\Gamma\), the minus sign coming from \(\frac{\mathrm{d}}{\mathrm{d}t}\Gamma^{-1}=-\Gamma^{-1}\dot\Gamma\Gamma^{-1}\) rather than from the law. With \(\Gamma^{-1}\dot\Gamma\Gamma^{-1}=\beta_{\Gamma}\Gamma^{-1}-(\lambda_{v1}/\rho^{2})\mu\mu^{\top}\) and \((\mu^{\top}\tilde\Theta_{v})^{2}=\rho(\bar\mu^{\top}\tilde\Theta_{v})^{2}\), (c) becomes
\begin{equation*}
-\tfrac{1}{2}\beta_{\Gamma}\|\tilde\Theta_{v}\|^{2}_{\Gamma^{-1}}
+\frac{\lambda_{v1}}{2\rho}(\bar\mu^{\top}\tilde\Theta_{v})^{2},
\end{equation*}
and since \(\rho\ge1\) the last term is no larger than \(\frac{1}{2}\lambda_{v1}(\bar\mu^{\top}\tilde\Theta_{v})^{2}\), so it cancels at most half of (a) and \(-\frac{1}{2}\lambda_{v1}(\bar\mu^{\top}\tilde\Theta_{v})^{2}-\frac{1}{2}\beta_{\Gamma}\|\tilde\Theta_{v}\|^{2}_{\Gamma^{-1}}\) remains. Group (a) is made definite in the directions not excited online by the data term, whose contraction is with the data information matrix \(M(t)\) of Assumption~\ref{ass:excitation}; the cross term of (b) is paired by \(2ab\le a^{2}/\epsilon+\epsilon b^{2}\) with \(\epsilon<2\lambda_{c1}\), leaving a fraction of \(-\lambda_{c1}\|\tilde\Theta_{c}\|^{2}\); and the terms left over, namely those produced by \(\mu=\psi_{x}(\hat e)\dot{\hat e}_{nom}\), by the actor remainder \(R(u_{rl}-u^{*})^{2}\), by \(\delta-\sqrt{\rho}\,\bar\mu^{\top}\tilde\Theta_{v}\) and by the constant \(\frac{1}{2}\lambda_{c2}\|\Theta^{*}\|^{2}\), are the \(\|\hat e\|^{2}\), the \(\|\tilde\Theta_{c}\|^{2}\) and the constant of what follows. Collecting the three gives
\begin{equation}
\dot V_{\theta} \le -\alpha_{\theta}\|\tilde\Theta\|^{2}
+ \gamma_{3}\|\hat e\|^{2} + \gamma_{4}\bar\delta^{2}
\label{eq:vtheta_dot}
\end{equation}
with \(\alpha_{\theta},\gamma_{3},\gamma_{4}>0\) depending on \(\lambda_{v1}\), \(\lambda_{v2}\), \(\lambda_{c1}\), \(\lambda_{c2}\), \(\alpha_{\psi}\), \(\Gamma_{\max}\) and the bounds of Assumption~\ref{ass:saturation}. This is the computation of \citet{NoPE} with two differences: the state is frozen on the flow interval, so the rate is that of the sampled-data law, and the data term, absent there, is what replaces the online PE condition. Without \eqref{eq:rank_condition} the second term of \(\dot\Theta_{v}\) would not contract toward \(\Theta^{*}\) and only a linear growth bound would follow.

(iii) \emph{Jump map.} The step \eqref{eq:jump} is one integration step of \eqref{eq:updates} over \(\kappa\), integrated as a fourth-order Runge--Kutta step, so the multiplier of the linear part is the stability function \(\mathcal{R}_{4}(-\kappa a)\) and not the Euler factor \(1-\kappa a\): for the actor \(a=\lambda_{c1}+\lambda_{c2}=80.2\) gives \(\kappa a=0.802\) and \(|\mathcal{R}_{4}(-\kappa a)|=0.451\), inside the region \(|\mathcal{R}_{4}(-z)|\le1\) for \(0\le z\le2.785\), and for the critic the rate is \(\lambda_{v1}\mu^{\top}\Gamma\mu/\rho\), likewise inside it. The quadratic part of \(V_{\theta}\) is therefore contracted by \(1-|\mathcal{R}_{4}(-\kappa a)|^{2}=0.797\) at every jump, and
\begin{equation}
V_{\theta}(\Theta^{+})-V_{\theta}(\Theta)
\le -\kappa\alpha_{\theta}\|\tilde\Theta\|^{2}
+ \kappa\gamma_{3}\|\hat e\|^{2} + \kappa\gamma_{4}\bar\delta^{2}
\label{eq:jump_decrease}
\end{equation}
holds with the same \(\alpha_{\theta}\) up to the factor \(1-|\mathcal{R}_{4}(-\kappa a)|^{2}=0.797\) multiplying \(\kappa\), i.e. with \(\kappa\) replaced by \(7.97\times10^{-3}\)~s; this is the discrete counterpart of \eqref{eq:vtheta_dot} and it requires only \(\alpha_{\theta}\kappa\le0.4\). Since \(\|\hat e\|\le\bar e\), \(V_{\theta}\) decreases at every jump with \(\|\tilde\Theta\|\ge\rho_{\theta}\) of \eqref{eq:rho_theta}.

(iv) \emph{Boundedness.} In the flow the weights are frozen, so \(V_{\theta}\) is constant on every interval and changes only at the jumps, where \eqref{eq:jump_decrease} applies: \(V_{\theta}(\Theta_{k})\) decreases by at least \(\kappa\alpha_{\theta}\|\tilde\Theta_{k}\|^{2}-\kappa\gamma_{3}\bar e^{2}-\kappa\gamma_{4}\bar\delta^{2}\), so once it exceeds the level that corresponds to \(\|\tilde\Theta\|>\rho_{\theta}\) it strictly decreases, and below that level it can grow by at most \(\kappa(\gamma_{3}\bar e^{2}+\gamma_{4}\bar\delta^{2})\) per jump. The sequence \(\{V_{\theta}(\Theta_{k})\}\) is therefore bounded. Since its limit points satisfy \(\limsup_{k}\|\tilde\Theta_{k}\|\le\rho_{\theta}\) and the flow does not change the weights, \(\Theta\in\mathcal{L}_{\infty}\) follows without a separate escape argument. \hfill\(\square\)

\noindent The lemma is stated for the hybrid law: \eqref{eq:vtheta_dot} and \eqref{eq:jump_decrease} are its flow and jump conditions, so the constant \(\bar\Theta_{c}\) entering Theorem~\ref{thm:main} is available before the tracking analysis. Two remarks on the constants. The constants \(\alpha_{\theta}\), \(\gamma_{3}\), \(\gamma_{4}\) of \eqref{eq:rho_theta} are not evaluated, a closed-form lower bound on \(\alpha_{\theta}\) being more conservative than useful; what Theorem~\ref{thm:main} takes from the lemma is the terminal ball \(\bar\Theta_{c}\), measured in the ultimate regime (\(\bar\Theta_{c}=2.1\) for \(t\ge20\)~s). And the ball \(\|\Theta_{c}(t)\|\le\bar\Theta_{c}\) is an ultimate statement, the actor overshooting toward \(\Theta_{v}(0)\) during the transient, which is why Theorem~\ref{thm:main} claims the tracking inequality only for \(t\ge T_{\theta}\).

\subsection{Absence of Zeno Behavior}
\label{subsec:zeno}

\begin{lemma}
\label{lem:zeno}
Let Assumptions~\ref{ass:disturbance_bounded}--\ref{ass:saturation} hold. (i) In the sampled implementation, \eqref{eq:trigger} gives \(t_{k+1}-t_{k}\ge T_{s}\) for all \(k\). (ii) For \eqref{eq:trigger_mixed} with \(\eta>0\), the intervals satisfy \(t_{k+1}-t_{k}\ge\eta/M_{e}>0\) in continuous time, \(M_{e}\) being any constant with \(\|\dot{\hat e}(t)\|\le M_{e}\) between triggers; such a constant exists, depending only on the bounds of Assumptions~\ref{ass:disturbance_bounded} and~\ref{ass:saturation} and on \(\bar z\) of Lemma~\ref{lem:obs}, and equals \(9.7\times10^{2}\) for the parameters of the study, this being the sup over the whole run, attained at \(t=0.03\)~s during the start-up peak of Section~\ref{subsec:triggering}.
\end{lemma}

\noindent\textit{Proof:} (i) is immediate, the condition being evaluated only on a grid of period \(T_{s}\). (ii) Between triggers the applied control is constant and the weights are frozen, so \eqref{eq:error_dynamics}, \eqref{eq:dob} and \eqref{eq:u_total} give \(\|\dot{\hat e}\|\le M_{e}\): the three saturated channels contribute at most \(M_{1}\), \(M_{2}\) and \(M_{3}\), the disturbance at most \(D_{0}\), the drift of the design model at most \(a_{2}M_{1}+a_{1}M_{2}\), and the input enters through \(b\) times its largest excursion over the run, so \(M_{e}\) is a finite combination of constants that are all known at design time; the value quoted below is the sharper supremum taken over the run itself. Since \(e_{r}(t_{k})=0\), \(\|e_{r}\|^{2}\) grows at most as \(M_{e}^{2}(t-t_{k})^{2}\) while the right-hand side of \eqref{eq:trigger_mixed} is at least \(\eta^{2}\), so a violation requires \(t-t_{k}>\eta/M_{e}\). \hfill\(\square\)

\noindent Statement (i) is implementation-level: it excludes Zeno behavior of the sampled mechanism, not of the continuous-time idealization. Statement (ii) is uniform in the state but requires \(\eta>0\); for \(\eta=0\) the same argument gives the state-dependent bound \(\sigma(t_{k})\|\hat e(t_{k})\|/M_{e}\), which degenerates as \(\hat e\to0\).

\subsection{Closed-Loop Stability}
\label{subsec:closed_loop}

Substituting \eqref{eq:u_total} and \eqref{eq:ucomp} into \eqref{eq:error_dynamics}, with \(b\,u_{comp}=-\mathrm{sat}_{M_{3}}(\hat\omega)=-\hat\omega+\varepsilon_{sat}\) and \(\|\varepsilon_{sat}\|\le2M_{3}\),
\begin{equation}
\dot e = Ae + Bb\,u_{rl} + B\tilde\omega + B\varepsilon_{sat}.
\label{eq:closed_loop}
\end{equation}
Write the learned input as a deviation from the Riccati policy, \(d_{u}:=b(u_{rl}-u^{*})\) with \(u^{*}=-bR^{-1}B^{\top}Pe\). Using \eqref{eq:are} as \(A^{\top}P+PA=-Q+b^{2}PBR^{-1}B^{\top}P\), the derivative of \(V_{e}=e^{\top}Pe\) along \eqref{eq:closed_loop} is
\begin{equation}
\begin{aligned}
\dot V_{e} &= -e^{\top}Qe - b^{2}e^{\top}PBR^{-1}B^{\top}Pe\\
&\quad + 2e^{\top}PB\big(d_{u}+\tilde\omega+\varepsilon_{sat}\big)\\
&\le -\lambda_{\min}(Q)\|e\|^{2}
+ 2e^{\top}PB\big(d_{u}+\tilde\omega+\varepsilon_{sat}\big),
\end{aligned}
\label{eq:ve_dot}
\end{equation}
the second quadratic term being dropped as negative semidefinite. It remains to bound the three cross terms, which is where trigger, observer bound and actor interact.

\emph{(i) Deviation of the learned input.} From \eqref{eq:actor_latched} and \(\psi_{x}^{\top}(e)\Theta^{*}=2Pe\),
\begin{equation}
\begin{aligned}
d_{u} &= -\tfrac{1}{2}\frac{b^{2}}{R}B^{\top}\Big[\psi_{x}^{\top}(\hat e(t_{k}))\Theta_{c}(t_{k}) - \psi_{x}^{\top}(e)\Theta^{*}\Big]\\
&= -\tfrac{1}{2}\frac{b^{2}}{R}B^{\top}\psi_{x}^{\top}(e)\tilde\Theta_{c}
 - \tfrac{1}{2}\frac{b^{2}}{R}B^{\top}\big[\psi_{x}^{\top}(\hat e(t_{k}))-\psi_{x}^{\top}(e)\big]\Theta_{c},
\end{aligned}
\label{eq:du_split}
\end{equation}
a scalar input deviation. The map \(z\mapsto B^{\top}\psi_{x}^{\top}(z)\Theta\) has gradient \([\Theta_{2},2\Theta_{3}]^{\top}\), hence Lipschitz constant \(2\|\Theta\|\), bounded by \(L_{\psi}=2\bar\Theta_{c}=4.2\) on the terminal ball \(\|\Theta_{c}\|\le\bar\Theta_{c}\); with \(\tilde z_{1,2}=[\tilde z_{1},\tilde z_{2}]^{\top}\), \(\|\hat e-e\|\le\|\tilde z_{1,2}\|+\|\varepsilon_{s}\|\), and the saturation excess \(\varepsilon_{s}\) is zero when the limits are inactive. Applying the Lipschitz bound to the two terms of \eqref{eq:du_split} separately,
\begin{equation*}
\begin{aligned}
|B^{\top}\psi_{x}^{\top}(e)\tilde\Theta_{c}|&\le2M_{\theta}\|e\|,\\
|B^{\top}[\psi_{x}^{\top}(\hat e(t_{k}))-\psi_{x}^{\top}(e)]\Theta_{c}|&\le2\bar\Theta_{c}\|\hat e(t_{k})-e\|,
\end{aligned}
\end{equation*}
and with \(\hat e(t_{k})-e=e_{r}+(\hat e-e)\), \(\|e_{r}\|\le\sigma\|\hat e\|\le\sigma(\|e\|+\|\tilde z_{1,2}\|+\|\varepsilon_{s}\|)\) and \(\Phi_{\sigma}:=\|\Theta_{c}\|\sigma\le\sqrt{\lambda_{\min}(Q)\beta_{val}}/g_{M}\) as in \eqref{eq:trigger}, the two terms give
\begin{equation*}
|d_{u}|\le\frac{b^{2}}{R}\Big[(M_{\theta}+\Phi_{\sigma})\|e\|
+(\bar\Theta_{c}+\Phi_{\sigma})\big(\bar z+\|\varepsilon_{s}\|_{\max}\big)\Big],
\end{equation*}
which with \(2ab\le a^{2}+b^{2}\) yields
\begin{equation*}
|d_{u}|^{2}\le\frac{2b^{4}}{R^{2}}(M_{\theta}+\Phi_{\sigma})^{2}\|e\|^{2}
+\frac{2b^{4}}{R^{2}}(\bar\Theta_{c}+\Phi_{\sigma})^{2}\big(\bar z+\|\varepsilon_{s}\|_{\max}\big)^{2}.
\end{equation*}
The constants of \eqref{eq:ae_az} are the coarser bounds obtained by substituting \(L_{\psi}=2\bar\Theta_{c}\), which are valid as long as \(\bar\Theta_{c}^{2}\ge2\) and \(\bar\Theta_{c}(\bar\Theta_{c}-1)\ge\Phi_{\sigma}\) (at the parameters of the study \(4.41\ge2\) and \(2.31\ge0.080\)), so that
\begin{equation}
|d_{u}|^{2} \le a_{e}\|e\|^{2} + a_{z} + a_{s},
\label{eq:du_bound}
\end{equation}
\begin{equation}
\begin{aligned}
a_{e} &= \Big(\tfrac{1}{2}\frac{b^{2}}{R}L_{\psi}\Big)^{2}\big(M_{\theta} + \Phi_{\sigma}\big)^{2},\qquad
a_{z} = \Big(\tfrac{1}{2}\frac{b^{2}}{R}L_{\psi}\bar\Theta_{c}\Big)^{2}\bar z^{2},\\
a_{s} &= \Big(\tfrac{1}{2}\frac{b^{2}}{R}L_{\psi}\bar\Theta_{c}\Big)^{2}\|\varepsilon_{s}\|_{\max}^{2},
\end{aligned}
\label{eq:ae_az}
\end{equation}
where \(M_{\theta}\) bounds \(\|\tilde\Theta_{c}\|\) (Lemma~\ref{lem:weights}), \(\bar z\) bounds \(\|\tilde z_{1,2}\|\) (Lemma~\ref{lem:obs}) and \(\|\varepsilon_{s}\|_{\max}\) is the saturation excess of the learning input. The weight error enters through \(M_{\theta}\) and the state error through \(a_{z},a_{s}\), so no product of unknown dynamical quantities remains. Of the three constants only \(a_{z}\) acts in the ultimate regime: \(a_{s}\) stems from the learning-side saturation, which is active only while \(|z_{2}|>M_{2}\) (\(t<1.42\)~s in the study), and the compensation saturation is never active, \(\varepsilon_{sat}\equiv0\) because \(|\hat\omega|\le0.28\ll M_{3}\), so \(\|\varepsilon_{sat}\|_{\max}=0\) and \(M_{3}\) enters the transient only: the second term of \eqref{eq:alpha_e} is \((\kappa_{e}^{2}/\gamma_{2})\bar\omega^{2}\), and this is the regime in which the numbers of Section~\ref{subsec:numeric} are computed.

\emph{(ii) Remaining terms.} For \(\gamma_{1},\gamma_{2}>0\),
\begin{equation}
\begin{aligned}
2e^{\top}PBd_{u} &\le \gamma_{1}\|e\|^{2}
+ \frac{\kappa_{e}^{2}}{\gamma_{1}}\big(a_{e}\|e\|^{2} + a_{z} + a_{s}\big),\\
2e^{\top}PB(\tilde\omega + \varepsilon_{sat}) &\le \gamma_{2}\|e\|^{2}
+ \frac{\kappa_{e}^{2}}{\gamma_{2}}\big(|\tilde\omega| + \|\varepsilon_{sat}\|_{\max}\big)^{2},
\end{aligned}
\label{eq:ve_young}
\end{equation}
with \(\kappa_{e}=\|PB\|\), \(d_{u}\) being scalar, and \(\|\varepsilon_{sat}\|_{\max}\) the compensation excess of \eqref{eq:saturation}. Taking \(\gamma_{1}=\kappa_{e}\sqrt{a_{e}}\),
\begin{equation}
\dot V_{e} \le -\alpha_{e}\|e\|^{2} + \Delta_{e},
\label{eq:ve_bound}
\end{equation}
\begin{equation}
\begin{aligned}
\alpha_{e} &= \lambda_{\min}(Q) - 2\sqrt{\kappa_{e}^{2}a_{e}} - \gamma_{2},\\
\Delta_{e} &= \frac{\kappa_{e}^{2}}{\gamma_{1}}(a_{z}+a_{s})
+ \frac{\kappa_{e}^{2}}{\gamma_{2}}\bar\omega^{2},
\end{aligned}
\label{eq:alpha_e}
\end{equation}
\(\bar\omega\) being the bound of Lemma~\ref{lem:obs}; the compensation excess does not enter, \(\varepsilon_{sat}\equiv0\) in the ultimate regime. The loop is therefore dissipative with rate \(\alpha_{e}>0\) if and only if \(2\sqrt{\kappa_{e}^{2}a_{e}}+\gamma_{2}<\lambda_{\min}(Q)\), a design condition on \(\beta_{val}\) since \(a_{e}\propto(M_{\theta}+\Phi_{\sigma})^{2}\) and \(\Phi_{\sigma}\propto\sqrt{\beta_{val}}\), and the residual set depends on the weights only through \(M_{\theta}\) and \(\bar\Theta_{c}\), so no product of two unknown dynamical quantities has to be bounded.

\emph{(iii) Composite function.} In the flow the weights are frozen, so with \(V=V_{e}+V_{o}+V_{\theta}\) and the residuals \(\Delta_{e}\), \(\Delta_{o}=2\|P_{s}B_{o}\|^{2}\nu^{5}D_{1}^{2}\) of \eqref{eq:alpha_e} and \eqref{eq:vo_dot},
\begin{equation}
\dot V \le -\alpha_{e}\|e\|^{2} - \frac{1}{2\nu}\|s\|^{2} + \Delta_{e}+\Delta_{o}
\label{eq:vdot_flow}
\end{equation}
outside the jumps. Because \(V_{\theta}\) is constant on every flow interval and \(\lambda_{\min}(P)\|e\|^{2}\le V_{e}\le\lambda_{\max}(P)\|e\|^{2}\), \(\lambda_{\min}(P_{s})\|s\|^{2}\le V_{o}\le\lambda_{\max}(P_{s})\|s\|^{2}\), \eqref{eq:vdot_flow} becomes a dissipation inequality in \(V\),
\begin{equation}
\begin{aligned}
&\dot V \le -c\,V + c\,V_{\theta} + \Delta_{e}+\Delta_{o},\\
&c=\min\Big\{\frac{\alpha_{e}}{\lambda_{\max}(P)},\ \frac{1}{2\nu\lambda_{\max}(P_{s})}\Big\},
\end{aligned}
\label{eq:vdot_flow_V}
\end{equation}
with \(V_{\theta}\) bounded by Lemma~\ref{lem:weights}, while at each jump
\begin{equation}
V(\Theta^{+})-V(\Theta)\le -\kappa\alpha_{\theta}\|\tilde\Theta\|^{2}+\kappa\gamma_{3}\bar e^{2}+\kappa\gamma_{4}\bar\delta^{2}
\label{eq:vjump}
\end{equation}
by \eqref{eq:jump_decrease}, \(V_{e}\) and \(V_{o}\) being continuous. Equations \eqref{eq:vdot_flow} and \eqref{eq:vjump} are the flow and jump conditions of the hybrid system.

\begin{theorem}
\label{thm:main}
Consider the closed loop formed by \eqref{eq:error_dynamics}, \eqref{eq:dob}, \eqref{eq:ucomp}, \eqref{eq:flow}--\eqref{eq:jump} and \eqref{eq:trigger}. Let Assumptions~\ref{ass:disturbance_bounded}--\ref{ass:bellman_bounded} hold and let the design satisfy
\begin{enumerate}
\item[(C1)] \(\lambda_{\min}(Q) > 2\sqrt{\kappa_{e}^{2}a_{e}} + \gamma_{2}\) for some \(\gamma_{2}>0\), with \(a_{e}\), \(\kappa_{e}\) as in \eqref{eq:ae_az} and \eqref{eq:ve_young};
\item[(C2$'$)] the initial weights satisfy \(\|\tilde\Theta(0)\|<\infty\), which only makes \(V_{\theta}(0)\) and \(\Theta\) locally bounded on the transient;
\item[(C2$''$)] there is a finite \(T_{\theta}\) such that \(\|\tilde\Theta(t)\|\le M_{\theta}\) for \(t\ge T_{\theta}\), with \(M_{\theta}\) the ultimate bound of Lemma~\ref{lem:weights} (\(T_{\theta}=13\)~s and \(M_{\theta}=10^{-2}\) in the study).
\end{enumerate}
Then there exist \(\alpha_{e}>0\) and \(\Delta_{e},\Delta_{o}<\infty\), given by \eqref{eq:alpha_e} and Lemma~\ref{lem:obs}, such that \(V\) satisfies \eqref{eq:vdot_flow} in the flow, \eqref{eq:vdot_flow_V} with \(c\) as defined there, and \eqref{eq:vjump} at the jumps, for \(t\ge T_{\theta}\), the interval \([0,T_{\theta}]\) being covered by the boundedness of \(V\) and of the weights (Lemma~\ref{lem:weights}). Consequently: (i) all closed-loop signals \(e\), \(\tilde z\), \(\Theta_{v}\), \(\Theta_{c}\), \(\Gamma\) are UUB; (ii) the tracking error satisfies
\begin{equation}
\limsup_{t\to\infty}\|e(t)\| \le c_{e}\sqrt{\Delta_{e}/\alpha_{e}},\qquad c_{e} = \Big(\frac{\lambda_{\max}(P)}{\lambda_{\min}(P)}\Big)^{1/2};
\label{eq:limsup}
\end{equation}
(iii) inter-event intervals are bounded below by \(T_{s}\), and by \(\eta/M_{e}\) for \eqref{eq:trigger_mixed}; (iv) the ultimate bound is proportional to \(D_{1}\) through the disturbance channel and to \(\bar\delta\) through the critic residual, and increases monotonically with \(\nu\), i.e. it improves with the observer bandwidth \(1/\nu\).
\end{theorem}

\noindent\textit{Proof:} \eqref{eq:vdot_flow} follows from \eqref{eq:ve_bound}, Lemma~\ref{lem:obs} and the fact that the weights are constant in the flow, and \eqref{eq:vdot_flow_V} from it by the equivalence of \(V_{e}\), \(V_{o}\) and \(\|e\|^{2}\), \(\|s\|^{2}\); \eqref{eq:vjump} is \eqref{eq:jump_decrease}. Condition (C1) gives \(\alpha_{e}>0\); (C2$'$) makes \(V_{\theta}(0)\) finite; and (C2$''$) is what makes \(a_{e}\), \(a_{z}\) finite in the regime where the inequality is claimed, the weight error before \(T_{\theta}\) being bounded but not small, which is why the two are separated. Statement (i) is the ultimate-boundedness conclusion for a hybrid system whose flow inequality is dissipative outside a compact set and whose jump map does not increase \(V\) outside a ball, applied to \eqref{eq:vdot_flow}--\eqref{eq:vjump} \citep{Goebel2012}, the bound on \(V_{\theta}\) being Lemma~\ref{lem:weights}. For statement (ii), dropping the negative \(\|s\|^{2}\) term in \eqref{eq:ve_bound} gives \(\dot V_{e}\le-(\alpha_{e}/\lambda_{\max}(P))V_{e}+\Delta_{e}\) in the flow, hence \(\limsup V_{e}\le\Delta_{e}\lambda_{\max}(P)/\alpha_{e}\), and \(\lambda_{\min}(P)\|e\|^{2}\le V_{e}\) gives \eqref{eq:limsup}. Statement (iii) is Lemma~\ref{lem:zeno}. Statement (iv) follows from \eqref{eq:alpha_e} and \(|\tilde\omega|\le c\nu D_{1}\), which give \(\Delta_{e}\propto\bar\omega^{2}\propto\nu^{2}\) and \(\Delta_{o}\propto\nu^{5}\): the residual set grows with \(\nu\) and shrinks with the bandwidth \(1/\nu\). \hfill\(\square\)

\noindent Statement (iv) concerns the parametric dependence of the certified bound and not its value; what the certificate provides is the checkable conditions (C1)--(C2$''$) and the explicit dependence on the design constants.

\subsection{Numerical Verification of the Constants}
\label{subsec:numeric}

Every constant can be computed, and (C1) decided numerically, for the parameters of the study; Table~\ref{tab:verify} collects the values. The constants are \(L_{\psi}=2\bar\Theta_{c}=4.2\), from the gradient of the actor map rather than assumed, \(g_{M}=3\), \(L_{a}=1\), \(\kappa_{e}=\|PB\|=0.993\), \(\lambda_{\min}(Q)=0.382\), \(\bar z=1.7\times10^{-2}\) and \(\bar\omega=5.8\times10^{-1}\) from Lemma~\ref{lem:obs}, and \(M_{\theta}=10^{-2}\), \(\bar\Theta_{c}=2.1\) from the measured behavior in the post-learning regime; the last two are the only quantities taken from simulation rather than design, and they enter differently: \(\bar\Theta_{c}\) only through \(a_{z}\) and \(a_{s}\), hence only the size of \(\Delta\), whereas \(M_{\theta}\) enters \(a_{e}\) and therefore both (C1) and \(\alpha_{e}\). The data information matrix of Assumption~\ref{ass:excitation} is positive definite along the run, \(\lambda_{\min}(M(t))\ge6.8\times10^{-5}\) over the whole run and \(\ge1.2\times10^{-4}\) once the transient is over.

\begin{table}[!tb]
\centering
\caption{Assessment of (C1) of Theorem~\ref{thm:main} for the parameters of the study, with \(\lambda_{\min}(Q)=0.382\), \(\gamma_{2}=0\) and \(a_{e}\) of \eqref{eq:ae_az}; the condition is \(\lambda_{\min}(Q)>2\kappa_{e}\sqrt{a_{e}}+\gamma_{2}\). It holds up to \(\beta_{val}=0.157\), which is the margin of the reported run$^{\dagger}$; the looser margins of Table~\ref{tab:compare} lie outside it.}
\label{tab:verify}
\footnotesize
\begin{tabular}{@{}lcccl@{}}
\toprule
\(\beta_{val}\) & \(\Phi_{\sigma}\) & \(a_{e}\) & \(2\kappa_{e}\sqrt{a_{e}}\) & (C1)\\
\midrule
0.05 & 0.046 & \(1.39\times10^{-2}\) & 0.234 & holds\\
0.10 & 0.065 & \(2.49\times10^{-2}\) & 0.313 & holds\\
0.15 & 0.080 & \(3.56\times10^{-2}\) & 0.375 & holds$^{\dagger}$\\
0.30 & 0.113 & \(6.65\times10^{-2}\) & 0.513 & violated\\
0.50 & 0.146 & \(1.07\times10^{-1}\) & 0.649 & violated\\
0.80 & 0.184 & \(1.67\times10^{-1}\) & 0.810 & violated\\
\bottomrule
\end{tabular}
\end{table}

\noindent The condition holds for \(\beta_{val}\le0.157\), and the reported run uses \(0.15\), so the accuracy measured in Section~\ref{sec:simulation} is the one the certificate covers; the looser margins of Table~\ref{tab:compare} do not, at \(2\kappa_{e}\sqrt{a_{e}}=0.649\) and \(0.810\) against \(\lambda_{\min}(Q)=0.382\). Since \(\Phi_{\sigma}=\sqrt{\lambda_{\min}(Q)\beta_{val}}/(g_{M}L_{a})\) and \(a_{e}=(\tfrac{1}{2}b^{2}L_{\psi})^{2}(M_{\theta}+\Phi_{\sigma})^{2}\), (C1) with \(\gamma_{2}=0\) reads \(\kappa_{e}b^{2}L_{\psi}(M_{\theta}+\Phi_{\sigma})<\lambda_{\min}(Q)\), and solving for the margin gives
\begin{equation}
\begin{split}
\beta_{val} &< \beta_{val}^{\max} =
\frac{(g_{M}L_{a})^{2}}{\lambda_{\min}(Q)}
\left(\frac{\lambda_{\min}(Q)}{\kappa_{e}b^{2}L_{\psi}} - M_{\theta}\right)^{2}\\
&\approx 0.0174\,g_{M}^{2},
\end{split}
\label{eq:betamax}
\end{equation}
i.e.\ \(0.157\) at \(g_{M}=3\), \(0.44\) at \(g_{M}=5\) and \(0.85\) at \(g_{M}=7\). Raising \(g_{M}\) raises the cap in proportion and costs more frequent updates: \(g_{M}=5\) and \(7\) skip \(36\%\) and \(24\%\) of the instants instead of \(58\%\), with the thickness error unchanged to \(0.2\%\) (Section~\ref{subsec:triggering}). At the margin of the reported run, with \(\gamma_{2}=(\lambda_{\min}(Q)-2\kappa_{e}\sqrt{a_{e}})/4\), the residual set is \(\Delta_{e}+\Delta_{o}=1.76\times10^{2}\) with \(\Delta_{o}=2.0\times10^{-7}\), \(\alpha_{e}=5.6\times10^{-3}\) and \(c_{e}\sqrt{\Delta_{e}/\alpha_{e}}=5.6\times10^{2}\), four orders of magnitude above the observed maximum of the tracking error, so the value is a conservative guarantee rather than a prediction.

\section{Results on the Identified Coating Model}
\label{sec:simulation}

\subsection{From the Identified Process to the Design Model}
\label{subsec:identification}

The study is run on the design model \eqref{eq:plant}, and this subsection records how that model is obtained from the coating line and what the study inherits from its derivation. The chain has three steps, and the first two are the experimental work of \citet{Roll}.

\emph{The records.} The three computer-controlled inputs of the line, pump rate, coating gap and web speed, are varied over sixteen parameter sets, each held for \(12\)~min so that the film reaches steady state and each coating \(120\)~mm of web (Section~\ref{subsec:platform} and Fig.~\ref{fig:rig}). For every frame the green channel is thresholded and the mean grey level of the coated region is recorded. The film is backlit, so that mean grey level is a monotone function of the light transmitted through the coating and hence of the wet thickness.

\emph{The calibration.} The thickness of each parameter set follows from the pre-metering relation \eqref{eq:mass_balance}, in which the pump rate, the web speed and the coated width are known. Plotting the mean grey level of the last \(6\)~min of each run against that thickness gives a power law with \(R^{2}=0.9895\) over the sixteen sets, and the \(5\)-$\mu$m target corresponds to \(\bar g=167.2\) counts. Around the set point the slope is \(0.030\)~$\mu$m per count, so over the range the loop has to hold the measurement is linear and the error coordinates of \eqref{eq:e_def} can be quoted in counts. This step turns a camera into an instrument, and it also fixes the gain of the model: one count is \(0.03\)~$\mu$m of wet thickness.

\emph{The identification.} A subspace method \citet{VanOverschee1994} is applied to the calibrated records, and models of order one to five are compared by their fit to the measured grey level. The second-order model fits best, so the process is represented by two states. The identification returns a model with two inputs, the pump rate and the coating gap, and one output, the grey level; its matrices are reported in \citet{Roll} and are not repeated here.

\emph{From that model to \eqref{eq:plant}.} Two steps take the identified model to the form used for the design. First, the pump-rate channel is kept, because the pump rate sets the thickness by pre-metering while the gap does not enter \eqref{eq:mass_balance}; the gap channel is left to the lumped disturbance, which is Assumption~\ref{ass:matched_disturbance}. Second, the command is quoted in grey counts, so that one unit of \(u\) is the change that shifts the steady thickness by one count, which fixes the input gain of the model by the choice of unit and lets thickness, cost weight and control effort be quoted in one and the same unit. The coefficients of the resulting pair, and the nominal poles they place, are those of \citet{Roll} for this line and are not repeated here; what the design uses is that they put the nominal bandwidth an order of magnitude below the observer bandwidth and two orders below the decision rate, and Section~\ref{subsec:robust} checks the conclusions against a \(\pm30\%\) change of them. The cost weights of the study are then chosen in the same units: \(R=1\) prices one count of command exactly as one count of thickness error, and \(Q=[2,1;1,1]\) is taken positive definite with \(\lambda_{\min}(Q)=0.382\), which is the quantity (C1) is stated in.

\emph{What is inherited and what is chosen.} The order of the model, the count-to-micrometre conversion and the two disturbance channels are measured quantities. The pair \(a_{1}\), \(a_{2}\) is the normalized representation of the identified dynamics adopted for the design. Because it is a normalized representation rather than a fit that this paper performs, the sensitivity of the conclusions to it is checked in Section~\ref{subsec:robust}, so nothing in the results below depends on the third digit of \(a_{1}\) or \(a_{2}\).

\emph{What the study does not do.} The integration runs at \(T_{s}=0.01\)~s, which is the decision rate of the LabVIEW program of the line, but it runs on \eqref{eq:plant} and not on the coater, and the disturbance is the two-component signal of Section~\ref{subsec:disturbances} rather than a record from the rig. The numbers below are therefore properties of the identified dynamics and of the design.

\subsection{Setup, Metrics and Reproducibility}
\label{subsec:setup}

The scheme is tested on the design model of Section~\ref{sec:problem} at \(T_{s}=0.01\)~s over \(30\)~s, i.e., over \(3001\) decision instants, integrated with a fixed-step fourth-order Runge--Kutta method. Scenario (S1) uses the constant set point \(y_{ref}=166.3\) (the \(5\)-$\mu$m wet target) and (S2) the reference \(y_{ref}=166.3+10\sin(0.5t)\), a \(\pm6\%\) sinusoidal modulation of the coat-weight target; in both \(d(t)=0.2\cos t+0.1\sin 3t\) and \(e(0)=[-y_{ref}(0),-\dot y_{ref}(0)]^{\top}\), so the line starts \(166.3\) counts below the target, i.e. with the die open and no coating on the web (\(e_{2}(0)=-5\) in (S2)). The observer uses \(L=[3,3,1]^{\top}\) and \(\nu=0.03\); learning rates and cost matrices are those of Section~\ref{subsec:ac}. The observer starts at \(z(0)=[e_{1}(0),e_{2}(0),0]^{\top}\), with correct state estimates and zero disturbance estimate, and \(\Gamma(0)=100I\). Handing the observer the initial state is an idealization that an output-feedback design cannot assume; it is made because the paper is about the event-triggered learning loop, and what the bounds of Lemma~\ref{lem:obs} describe is the plateau the estimates reach, not the speed with which they get there.

Thickness accuracy is reported as the standard deviation \(\sigma_{e}\) and the maximum \(|e_{1}|\) of the thickness error over the last five seconds, a window in which the start-up transient is over and the loop is in the regime the certificate describes, in counts and as a percentage of the \(166.3\)-count set point. R.m.s. and mean-square figures are avoided for the thickness error, since it has a small non-zero mean and a mean-square statistic would mix that offset with the uniformity of the film, which is the quantity \(\sigma_{e}\) reports. The control effort is different, because the pump draws power in proportion to \(u^{2}\), so the actuator activity is reported as \(\mathrm{RMS}(u-u_{eq})\), the deviation of the command from its feedforward value, and that is what the update saving is traded against.

The weights are drawn as \(\Theta_{v}(0)=20\eta_{1}\), \(\Theta_{c}(0)=20\eta_{2}\), with \(\eta_{1},\eta_{2}\) the first six outputs of a Mersenne--Twister generator seeded with \(25\):
\begin{equation}
\Theta_{v}(0)=\begin{bmatrix}17.40\\11.65\\5.58\end{bmatrix},\qquad
\Theta_{c}(0)=\begin{bmatrix}3.72\\8.22\\2.35\end{bmatrix}.
\label{eq:weights0}
\end{equation}
This is the only random element, so the numbers are exactly reproducible from \eqref{eq:weights0}; camera noise is introduced in Section~\ref{subsec:robust}. The offline set is the \(81\) points of a \(9\times9\) grid over \([-2,2]^{2}\); being symmetric, it gives \(\sum_{i}\psi_{x}(z_{i})\psi_{x}^{\top}(z_{i})=\mathrm{diag}(540,270,540)\) in closed form, so the first condition of Assumption~\ref{ass:excitation} holds with \(\alpha_{\psi}=270\) and the second is verified in Section~\ref{subsec:numeric}.
\subsection{Thickness Regulation and Disturbance Estimation}
\label{subsec:tracking}

\begin{figure}[!tb]
\centering
\includegraphics[width=0.70\textwidth,height=0.72\textheight,keepaspectratio]{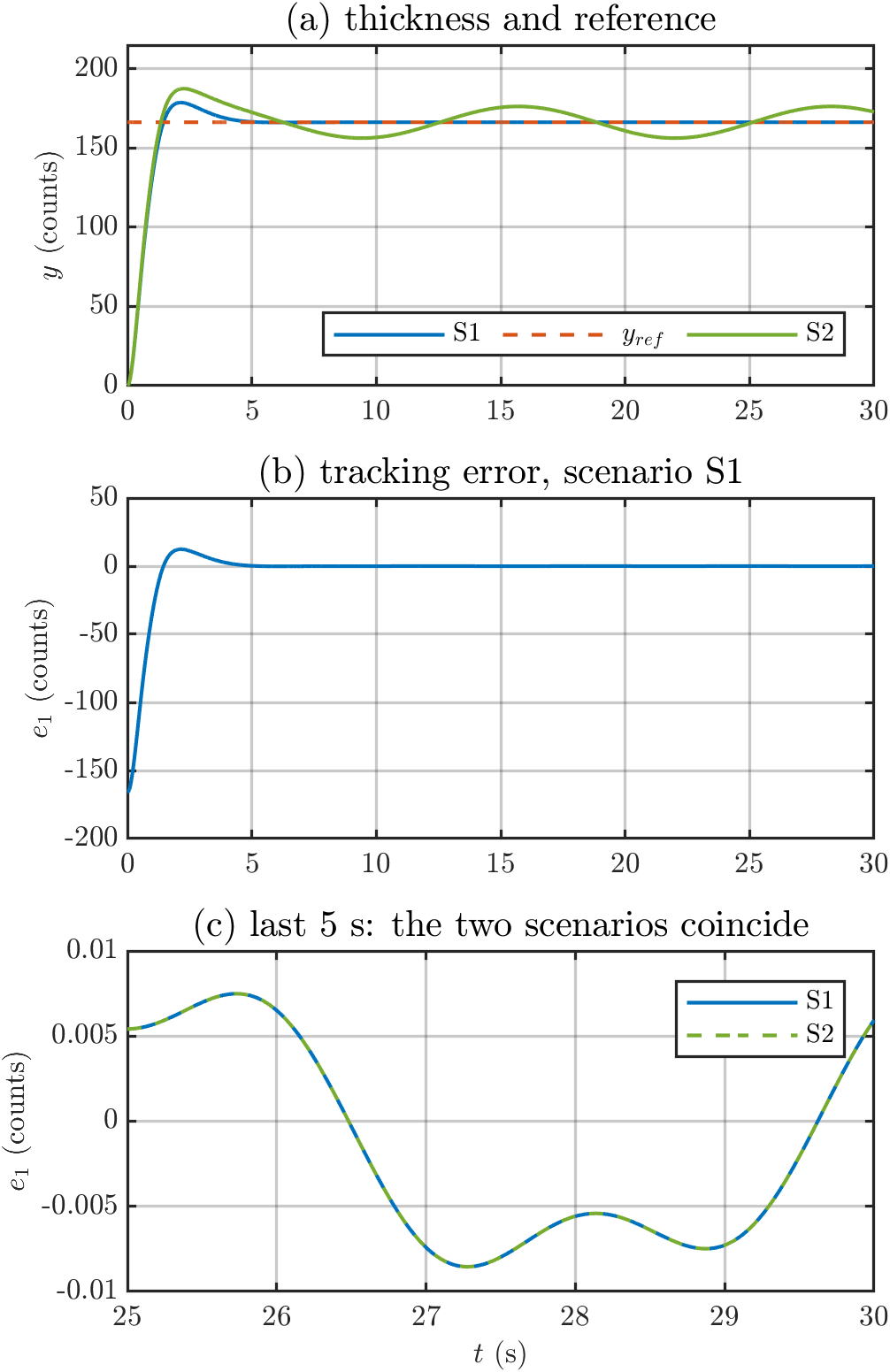}
\caption{(a) Thickness \(y\) and reference for the two scenarios. (b) Thickness error of (S1). (c) The same error over the last \(5\)~s, where the two scenarios coincide: the error dynamics \eqref{eq:error_dynamics} are written in error coordinates, so the reference cancels and only \(e_{2}(0)\) differs.}
\label{fig:track}
\end{figure}

Fig.~\ref{fig:track} shows the regulated thickness. Both scenarios reach a neighbourhood of the target within about \(5\)~s and then hold it: over the last five seconds \(\sigma_{e}=5.76\times10^{-3}\) counts, i.e. \(0.0035\%\) of the set point, with a maximum deviation of \(8.55\times10^{-3}\) counts (\(0.0051\%\)) and \(5.93\times10^{-3}\) counts at \(t=30\)~s. In thickness terms the film is held to \(1.7\times10^{-4}\)~$\mu$m of the \(5\)-$\mu$m target; the figure is quoted for scale only, because at this level the camera repeatability, not the loop, would set the measurement in practice (Section~\ref{subsec:robust}). The comparison must then be made between like quantities: the disturbance \(d(t)\) has a peak of \(0.278\) counts, but the thickness channel attenuates it, \(|1/(-\omega^{2}+a_{2}+\mathrm{j}a_{1}\omega)|\) being \(1/1.5\) at \(\omega=1\) and \(1/9.2\) at \(\omega=3\), so the open loop would carry a thickness error of \(0.095\) counts standard deviation and \(0.13\) counts peak, i.e. \(0.057\%\). The loop brings that to \(0.0035\%\): a rejection by a factor of \(16\), or \(24\)~dB, at the disturbance frequencies. Comparing the peak of \(d(t)\) with the standard deviation of \(e_{1}\) would give twice that, which is why the numbers above are the standard deviation against the standard deviation and the peak against the peak (\(0.079\%\) to \(0.0051\%\), a factor of \(15\)). The control settles at the feedforward value, \(u_{eq}=166.3\) in (S1) and \(u_{eq}\in[155.7,176.9]\) in (S2), which is the pump rate the recipe requires. The two scenarios agree to seven significant digits because \eqref{eq:error_dynamics} is written in error coordinates and \(u_{eq}\) uses the same reference in plant and controller, so the reference derivatives cancel and only \(e_{2}(0)\) differs, becoming negligible within \(15\)~s (Fig.~\ref{fig:track}(c)). The agreement is therefore a consistency check of the implementation rather than evidence about the line. The evidence that the loop tracks a change of target without retuning is that neither the accuracy nor the trigger count changes: both give \(1252\) triggers, the instants differing in the first second (counts by window \([0,1]\), \([1,5]\) and \([5,30]\)~s: \(98\), \(210\), \(944\)).

\begin{figure}[!tb]
\centering
\includegraphics[width=0.70\textwidth,height=0.72\textheight,keepaspectratio]{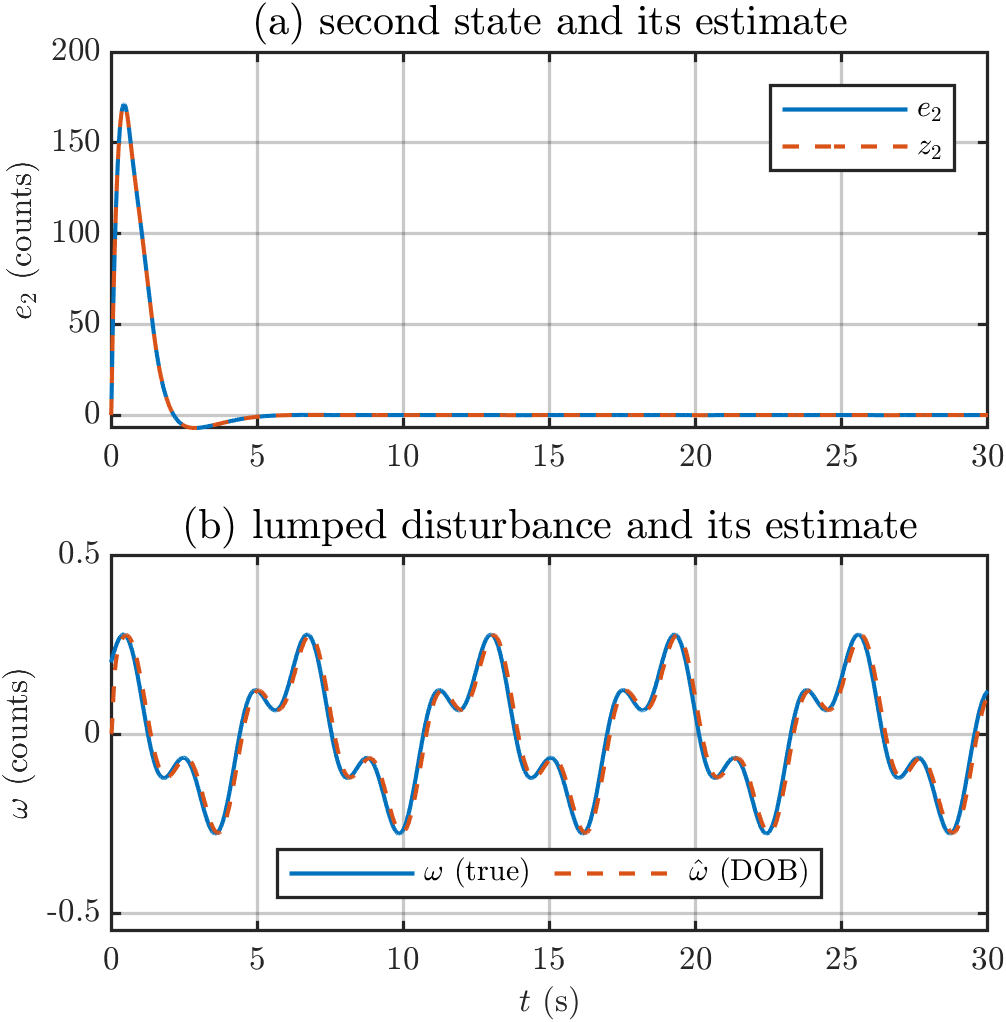}
\caption{(S1) (a) Second state \(e_{2}\) and its estimate \(z_{2}\). (b) Lumped disturbance \(d\) and its estimate \(\hat\omega\). \(e_{1}\) is omitted, being indistinguishable from \(z_{1}\) at the scale of Fig.~\ref{fig:track}.}
\label{fig:obs}
\end{figure}

Fig.~\ref{fig:obs} compares the estimates with the true states, which they follow once the transient is over: over the last five seconds the maximum state errors are \(1.3\times10^{-5}\) and \(1.3\times10^{-3}\) against the bounds \(5.2\times10^{-4}\) and \(1.7\times10^{-2}\) of Lemma~\ref{lem:obs}, and the disturbance estimate has a mean absolute error of \(2.2\times10^{-2}\) counts against a peak of \(0.28\) (\(8\%\)) and a maximum of \(4.4\times10^{-2}\) against the bound \(5.8\times10^{-1}\). The lag appears mainly on the \(3\)~rad/s component, as expected at \(33\)~rad/s bandwidth, while the \(1\)~rad/s component is reproduced almost exactly, as Lemma~\ref{lem:obs} predicts. This is the property that matters on the line: the compensation \(u_{comp}\) is only as good as the disturbance estimate at the roller and pump frequencies, and the estimate is accurate at the low frequency where the bead modulation is largest.

Three ablations isolate the effect of the time constant, the sampling period and the data set. Halving the time constant to \(\nu=0.02\) lowers the late-window \(\sigma_{e}\) to \(3.77\times10^{-3}\) counts (\(0.0023\%\)) and raising it to \(\nu=0.05\) increases it to \(9.93\times10^{-3}\) (\(0.0060\%\)): factors of \(1.53\) and \(1.72\) for ratios of \(1.5\) and \(1.67\), i.e. the thickness error scales as \(\nu\), as the disturbance channel of Lemma~\ref{lem:obs} predicts; the price is the noise gain discussed in Section~\ref{subsec:robust}, so \(\nu\) trades uniformity against camera noise. Halving and doubling the sampling period gives \(\sigma_{e}=5.75\), \(5.76\) and \(5.78\times10^{-3}\) counts with \(1663\), \(1252\) and \(1064\) updates, the minimum inter-event interval equalling \(T_{s}\) in each case, which is statement (i) of Lemma~\ref{lem:zeno} observed rather than assumed. Reducing the offline set from \(81\) to \(25\) points leaves \(\sigma_{e}\) unchanged at \(5.76\times10^{-3}\) counts (\(1286\) updates) and moves the final weight error from \(2.49\) to \(2.48\times10^{-3}\), so the set matters only through \eqref{eq:rank_condition}.
\subsection{Control Effort and Triggering}
\label{subsec:triggering}

\begin{figure}[!tb]
\centering
\includegraphics[width=0.70\textwidth,height=0.72\textheight,keepaspectratio]{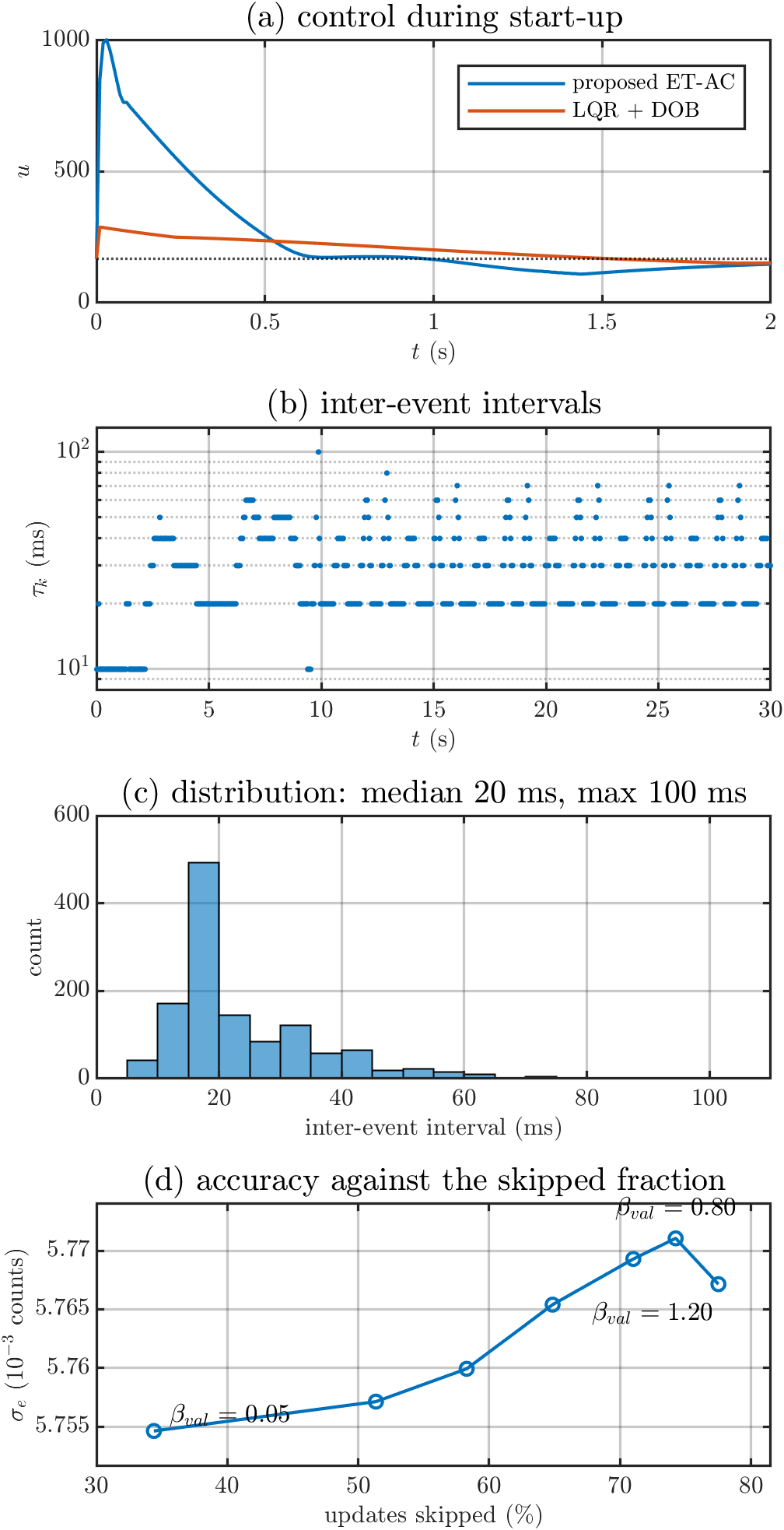}
\caption{Triggered mechanism of (S1). (a) Control during start-up against the linear-quadratic benchmark, the peak stemming from the initialized weights \eqref{eq:weights0}. (b) Inter-event intervals \(\tau_{k}\). (c) Their distribution. (d) Late-window thickness error \(\sigma_{e}\) against the fraction of skipped updates, one point per margin \(\beta_{val}\); the margin enters only through the horizontal position, the vertical spread being \(0.3\%\).}
\label{fig:trigger}
\end{figure}

The composite control peaks at \(1001.7\) in (S1) and \(1032.5\) in (S2) at \(t=0.03\)~s (Fig.~\ref{fig:trigger}(a)). The peak is a start-up artefact rather than a property of the learned policy: at the first trigger the actor \eqref{eq:actor_latched} evaluates to \(-\tfrac{1}{2}(b/R)[z_{1}\Theta_{c,2}+2z_{2}\Theta_{c,3}]\) with \(z_{1}\approx-166.3\), \(z_{2}\approx1.7\) and \(\Theta_{c,2}=8.22\) from \eqref{eq:weights0}, i.e., \(684\) units before the \(166.3\) of the feedforward, or \(850.0\) of the \(1001.7\). The rest comes from the next triggers, at which the actor re-evaluates with \(\Theta_{c,2}\) already advanced from \(8.22\) toward \(\Theta_{v,2}=11.65\) by the jump, to \(10.6\) at the second and \(10.8\) at the third, while \(z_{2}\) has grown to \(19.7\) and contributes through the third weight, so that the actor supplies \(835.5\) at the peak; the zero-initialized variant of Table~\ref{tab:compare}, whose peak is \(179.1\), confirms the attribution. The excursion is produced by the random initialization and would vanish at the optimum, where the linear-quadratic controller applies at most \(121.7\) units above the feedforward (red curve, peak \(288=166.3+121.7\)). Two remedies exist, one demonstrated below: a smaller \(\|\Theta_{c}(0)\|\) with the cap \eqref{eq:sigmabar}, or a reference ramp. The plant has no actuator saturation, so peaks are reported rather than clipped.

Of the \(3001\) decision instants, \(1252\) (\(41.7\%\)) trigger an update and \(1749\) (\(58.3\%\)) hold the previous weights. The mean inter-event interval is \(24.0\)~ms, the median \(20\)~ms, the minimum \(10\)~ms and the maximum \(100\)~ms; \(17\%\) of the intervals are a single sampling period and \(68\%\) at most two, so at this margin the mechanism fires on most multiples of \(T_{s}\) (Fig.~\ref{fig:trigger}(c)). Intervals are not uniform in time (Fig.~\ref{fig:trigger}(b)): the mechanism fires at \(98\)~Hz during the first second and \(38\)~Hz in the settled regime, as predicted by the state dependence of \(\sigma(t)\). Between triggers \eqref{eq:flow} holds, so neither actor, residual nor the extrapolation over the \(81\) points is computed and only the test \eqref{eq:trigger} runs: the mean cost per instant falls from \(8\times10^{3}\) to \(3.3\times10^{3}\) operations, the factor of \(2.4\) of Section~\ref{subsec:ac}. Varying \(\beta_{val}\) from \(0.05\) to \(1.2\) gives a skipped fraction from \(34.4\%\) to \(77.5\%\) with \(\sigma_{e}\) between \(5.755\) and \(5.771\times10^{-3}\) counts, i.e. \(0.0035\%\) of the target: the film uniformity is insensitive to the update ratio over that range, which is what allows the margin to be set by the certificate rather than by the accuracy. The \(0.15\) used here is the largest margin for which (C1) holds at \(g_{M}=3\) (Section~\ref{subsec:numeric}); the \(\beta_{val}=0.8\) row of Table~\ref{tab:compare} is the aggressive alternative, which lies outside the certified region and skips \(74.2\%\) at the same accuracy. The two ways of buying the certificate cost the same: \(\beta_{val}=0.8\) with \(g_{M}=7\) also satisfies (C1), and skips \(58.1\%\) with \(\sigma_{e}=5.760\times10^{-3}\), indistinguishable from the run reported here.

The limit \(M_{3}=50\) is never active, since \(|\hat\omega|\le0.28\) over the whole run; the learning-side limits act only in the start-up transient, where \(|z_{2}|\) exceeds \(M_{2}=50\) up to \(171\) during the first \(1.42\)~s (\(136\) samples), while \(|z_{1}|\le166.3<M_{1}\) throughout, so the saturation error is bounded, acts at the learning input only and is confined to a finite-time transient, as Assumption~\ref{ass:saturation} requires.

\subsection{Convergence to the Riccati Optimum}
\label{subsec:weights_sim}

\begin{figure}[!tb]
\centering
\includegraphics[width=0.70\textwidth,height=0.72\textheight,keepaspectratio]{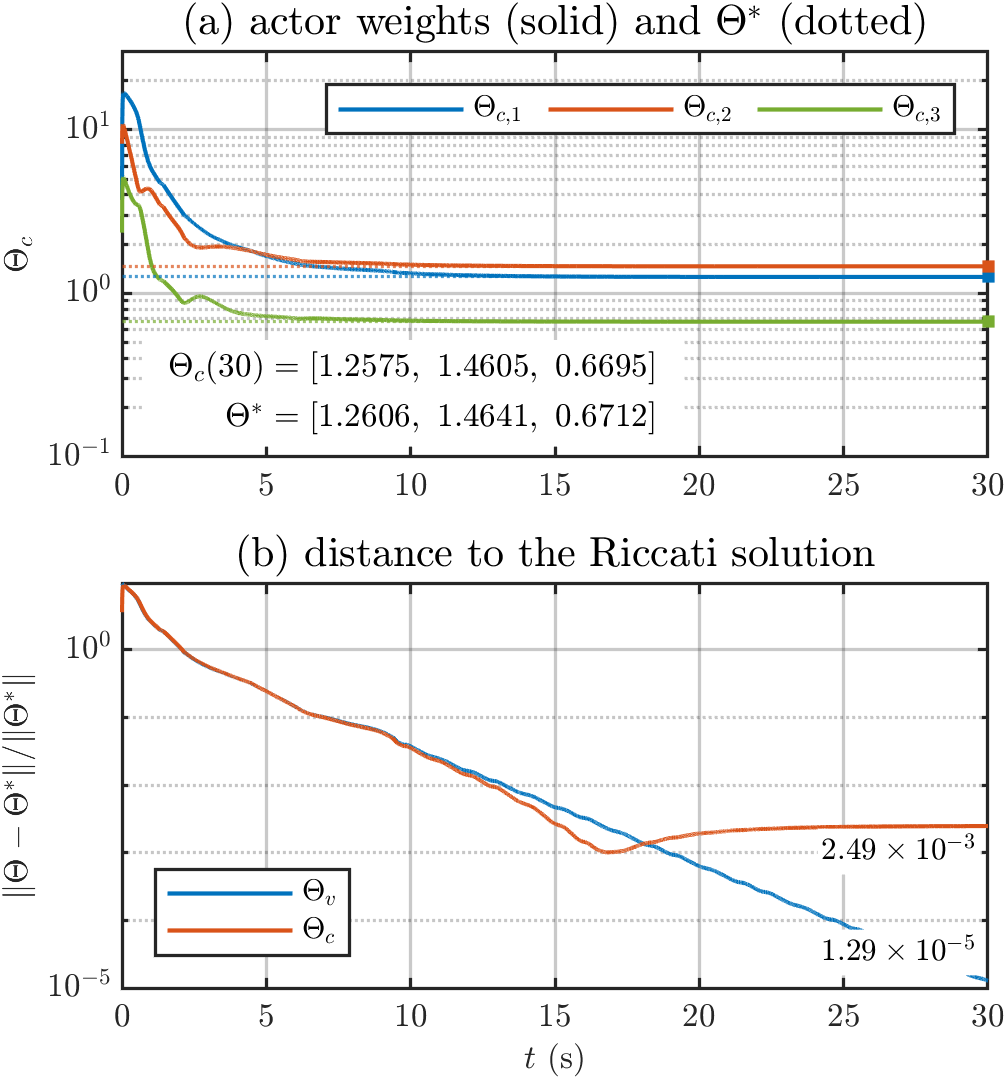}
\caption{(a) Actor weights (solid) against \(\Theta^{*}\) of \eqref{eq:riccati_weights} (dotted), with the values at \(t=30\)~s and those of \(\Theta^{*}\) marked. (b) Distance to \(\Theta^{*}\), logarithmic scale, with the terminal values marked.}
\label{fig:weights}
\end{figure}

Because model and cost are known, the optimum of \eqref{eq:cost} is computable and near-optimality can be tested rather than asserted. Solving \eqref{eq:are},
\begin{equation}
P=\begin{bmatrix}1.26063 & 0.73205\\ 0.73205 & 0.67120\end{bmatrix},
\label{eq:riccati_solution}
\end{equation}
\begin{equation}
\Theta^{*}=\begin{bmatrix}1.26063\\ 1.46410\\ 0.67120\end{bmatrix},\qquad
K^{*}=\begin{bmatrix}0.73205\\ 0.67120\end{bmatrix}^{\top},
\label{eq:riccati_weights}
\end{equation}
with \(\lambda(P)=\{0.1768,1.7551\}\) and closed-loop eigenvalues \(-1.0856\pm\mathrm{j}0.7440\). The actor and critic reach these values from \eqref{eq:weights0}: at \(t=30\)~s,
\begin{equation}
\Theta_{c}(30)=\begin{bmatrix}1.25749\\1.46046\\0.66953\end{bmatrix},\qquad
\Theta_{v}(30)=\begin{bmatrix}1.26065\\1.46412\\0.67120\end{bmatrix},
\label{eq:weights30}
\end{equation}
a relative error of \(2.5\times10^{-3}\) for the actor and \(1.3\times10^{-5}\) for the critic, from initial errors of \(3.6\) and \(9.6\). The critic is within \(6\times10^{-4}\) after \(20\)~s and at \(1.3\times10^{-5}\) at \(30\)~s; the actor does not follow it to zero but settles at \(2.5\times10^{-3}\), and that offset is structural rather than a slow transient. At the fixed point of the third row of \eqref{eq:updates} with \(\Theta_{v}=\Theta^{*}\), the balance of the \(\lambda_{c1}\) and \(\lambda_{c2}\) terms gives \(\Theta_{c}=(\lambda_{c1}/(\lambda_{c1}+\lambda_{c2}))\Theta^{*}\), a contraction of \(\lambda_{c2}/(\lambda_{c1}+\lambda_{c2})=2.49\times10^{-3}\), which is the value measured; the actor's approach is also not monotone at the start, overshooting to \(9.1\) in relative norm at \(t=0.05\)~s as \(\|\Theta_{c}\|\) rises to \(20.5\) toward \(\Theta_{v}(0)\), and it becomes monotone after the first few triggers (Fig.~\ref{fig:weights}). Since the actor produces the gain \([\Theta_{c,2}/2,\Theta_{c,3}]=[0.7302,0.6695]\) against the optimal \([0.7321,0.6712]\), the learned policy reproduces the optimal gain to within \(0.25\%\): optimality is established by this independent computation, the Lyapunov analysis giving boundedness only. Reducing \(\lambda_{c2}\) would remove the offset at the price of a less well-conditioned actor law; it is not needed here, because what the coating asks for is the gain, and the gain is within a quarter of a percent.

\subsection{Comparison with Alternative Controllers}
\label{subsec:compare}

Table~\ref{tab:compare} compares the scheme with five alternatives on the same plant, observer and initial condition: a PI controller with the observer, its gains being the corresponding entries of the linear-quadratic solution of the plant augmented with an integrator, with and without a clamp on its integrator; the observer alone; the linear-quadratic controller without and with the observer; and the same actor-critic law with the trigger removed, so that each of the last four isolates one component.

The observer accounts for most of the uniformity: removing it from the linear-quadratic controller raises \(\sigma_{e}\) from \(5.74\times10^{-3}\) to \(6.62\times10^{-2}\) counts, \(0.0034\%\) to \(0.040\%\) of the target, a factor of \(11.5\), which confirms that it is the periodic gap and pump disturbance, not the gain, that limits the film. The learning module adds a measurable but modest improvement over compensation alone: \(8.99\) to \(5.76\times10^{-3}\) counts, a factor of \(1.56\), and a cost from \(1.45\) to \(1.07\times10^{-3}\); the observer cancels the disturbance and the actor supplies the feedback that is optimal for what is left, which is why its step is smaller than the observer's, though still a fifth of the observer's factor. The event-triggered implementation costs almost nothing in accuracy: \(5.76\) against \(5.74\times10^{-3}\) counts for the continuously updated actor-critic, \(0.3\%\), for \(1252\) updates instead of \(3000\). On a line, that is the difference between a learning law that can share the real-time target with the motion system and one that cannot, since it is the update, not the actor, that dominates the load. Finally, the learned controller recovers the linear-quadratic one with the ideal observer to within \(0.4\%\) in \(\sigma_{e}\) and \(0.9\%\) in cost, although it never solves \eqref{eq:are} while the latter is given the exact solution.

The PI controller is six times worse, and \(4.7\) times worse once its integrator is clamped to the range in which the integral action cannot exceed the feedforward command it complements (\(26.9\) against \(5.76\times10^{-3}\) counts); its gains are those stated in Section~\ref{subsec:setup}, namely the linear-quadratic solution of the integrator-augmented plant with the weights given there, so the comparison is with this PI design and not with PI control in general, and the clamped version is reported only so that the comparison does not rest on a windup artefact. Rows four and six favour neither: where the closed form is available the ARE is cheaper to compute than to learn, so the law saves no steady-state computation, and its justification is that it produces the optimal gain from the operation of the loop, tracks a family of optima as the coat-weight recipe changes (Section~\ref{subsec:reweight}), and carries the constrained extensions the ARE cannot. Rows eight and nine are variants: the eighth uses \(\beta_{val}=0.8\), skipping \(74.2\%\) of the updates with \(\sigma_{e}\) retained to \(0.2\%\), at the price of leaving the certified region; the ninth sets \(\Theta(0)=0\) with the capped threshold and peaks at \(179.1\), i.e., \(108\%\) of the feedforward instead of \(602\%\), with \(\sigma_{e}=5.76\times10^{-3}\) counts and \(957\) updates. Zero initialization is admissible only with the cap: without it \(\sigma(0)\) is infinite, \eqref{eq:trigger} never fires, and the loop degenerates to the observer alone (\(8.99\times10^{-3}\), row three), which is the behaviour of a line whose learning law has been switched off.

\begin{table}[!t]
\centering
\caption{Comparison on one plant, observer and initial condition. \(\sigma_{e}\) and \(\max|e_{1}|\) are in \(10^{-3}\) counts over the last \(5\)~s, with the same quantity as a percentage of the \(166.3\)-count set point in parentheses; \(J=\int_{25}^{30}(e^{\top}Qe+Ru_{rl}^{2})\,\mathrm{d}t\); ``updates'' counts weight updates over the \(3001\) decision instants; \(\mathrm{RMS}(u-u_{eq})\) is the root-mean-square deviation of the command from its feedforward value, i.e. the actuator activity. An ideal observer means one initialized at the true state and free of measurement noise; the linear-quadratic rows apply the optimal gain to the observer state.}
\label{tab:compare}
\footnotesize\setlength{\tabcolsep}{3pt}
\begin{tabular}{@{}lcccccc@{}}
\toprule
Controller & \(\sigma_{e}\) & \(\max|e_{1}|\) & peak \(|u|\) & RMS\((u-u_{eq})\) & \(J\) & updates\\
 & \footnotesize\(10^{-3}\) counts (\%) & \footnotesize\(10^{-3}\) counts (\%) & & & &\\
\midrule
PI + DOB & \(34.46\) \((0.0207)\) & \(71.17\) \((0.0428)\) & \(1054.3\) & \(0.264\) & \(2.19\times10^{-1}\) & \(0\)\\
PI + DOB, anti-windup & \(26.92\) \((0.0162)\) & \(55.24\) \((0.0332)\) & \(1054.3\) & \(0.243\) & \(1.31\times10^{-1}\) & \(0\)\\
DOB only & \(8.99\) \((0.0054)\) & \(12.39\) \((0.0075)\) & \(166.6\) & \(0.169\) & \(1.45\times10^{-3}\) & \(0\)\\
LQR (observer, no DOB) & \(66.19\) \((0.0398)\) & \(97.57\) \((0.0587)\) & \(288.0\) & \(0.069\) & \(9.47\times10^{-2}\) & \(0\)\\
LQR + DOB & \(5.74\) \((0.0034)\) & \(8.47\) \((0.0051)\) & \(288.0\) & \(0.174\) & \(1.057\times10^{-3}\) & \(0\)\\
Actor-critic, every instant & \(5.74\) \((0.0034)\) & \(8.47\) \((0.0051)\) & \(970.0\) & \(0.174\) & \(1.057\times10^{-3}\) & \(3000\)\\
Proposed (ET-AC) & \(5.76\) \((0.0035)\) & \(8.55\) \((0.0051)\) & \(1001.7\) & \(0.174\) & \(1.067\times10^{-3}\) & \(1252\)\\
Proposed, \(\beta_{val}=0.8\) & \(5.77\) \((0.0035)\) & \(8.61\) \((0.0052)\) & \(961.3\) & \(0.174\) & \(1.072\times10^{-3}\) & \(773\)\\
Proposed, \(\Theta(0)=0\), capped & \(5.76\) \((0.0035)\) & \(8.55\) \((0.0051)\) & \(179.1\) & \(0.174\) & \(1.067\times10^{-3}\) & \(957\)\\
\bottomrule
\end{tabular}
\end{table}

\subsection{Robustness}
\label{subsec:robust}

Table~\ref{tab:robust} reports the behaviour under plant--model mismatch and measurement noise, neither present in the design. The plant parameters are scaled by \(f\in\{0.7,1.3\}\), \(a_{1}\mapsto fa_{1}\), \(a_{2}\mapsto fa_{2}\), \(b\mapsto(2-f)b\), the controller keeping nominal parameters; the choice for \(b\) makes the cases equally distant, \(a_{1}b\) and \(a_{2}b\) both scaling by \(f(2-f)=0.91\). On the line these cases stand for a change of the coating liquid or of the bead regime, which alters the identified coefficients while the controller keeps the ones from commissioning.

The first finding is negative: under mismatch the learned controller and the linear-quadratic one agree to within \(0.6\%\) (\(4.45\) against \(4.43\times10^{-3}\) counts at \(-30\%\), \(8.17\) against \(8.14\times10^{-3}\) at \(+30\%\)), so the learned gain remains at the nominal Riccati gain. This follows from the structure of \eqref{eq:residual}, evaluated on the design model: a mismatch changes the plant but not the residual, so the law converges to the same fixed point. The learning module therefore adds no robustness beyond the observer in this formulation; the observer does, a \(\pm30\%\) change of the plant coefficients altering \(\sigma_{e}\) by less than a factor of two with the loop stable in both directions, which is the behaviour that matters on a line, where the bead regime does drift.

The second finding concerns the cost of the high-gain observer, in the camera rather than in the process. With measurement noise of standard deviation \(10^{-3}\) counts the thickness error is \(5.77\times10^{-3}\) counts on average over six noise draws (\(5.73\)--\(5.82\)), unchanged within the comparison's accuracy, while the control activity \(\mathrm{RMS}(u-u_{eq})\) rises from \(0.174\) to \(0.312\). At \(10^{-2}\) counts the activity reaches \(2.60\), a factor of \(15\), and the thickness error averages \(6.40\times10^{-3}\) over the six draws (\(5.98\)--\(6.98\)), worse than the noise-free \(5.76\). That worsening is not an effect of learning either: the linear-quadratic controller with the ideal observer, which does not learn at all, moves to exactly the same value (\(6.40\) against \(6.40\times10^{-3}\) at the same draws) and the noise-driven component of the compensation is what dominates the residual, a zero-mean dither whose precise effect depends on the draw, which is why it is the six-draw average that the table quotes. The gain \(1/\nu^{3}=3.7\times10^{4}\) amplifies camera noise in the disturbance channel, and the amplification appears in the actuator rather than in the thickness because the noise is zero-mean and filtered by the loop; this is the known price of a high-gain observer and it is why the observer bandwidth is a compromise with the camera, not with the process. The noise also destroys the efficiency of the triggering: instants rise from \(1252\) to \(2681\) and \(2798\), so the mechanism updates at almost every instant and the saving collapses from \(58\%\) to \(11\%\) and to \(7\%\), the observed state being precisely what the noise contaminates. A remedy, not implemented here, is low-pass filtering of the signal used in \eqref{eq:trigger} below the observer bandwidth, or a median filter on the grey level, which leaves the analysis intact as it uses only the bound on \(\|e_{r}\|\); this is a limitation, and it is item (iii) of the future work. The noise levels used are also optimistic: \(10^{-2}\) counts is \(0.3\)~nm of thickness equivalent, whereas a real camera-and-illumination chain on a moving web repeats to a fraction of a count, so the noise cases should be read as a sensitivity study of the observer, not as a prediction.

\begin{table}[!tb]
\centering
\caption{Robustness against the linear-quadratic benchmark with the ideal observer; columns two and three are \(\sigma_{e}\) in \(10^{-3}\) counts, with \(\Delta u=u-u_{eq}\). The noise rows are the mean over six noise draws; the ranges are quoted in the text.}
\label{tab:robust}
\footnotesize
\setlength{\tabcolsep}{4pt}
\begin{tabular}{@{}lcccc@{}}
\toprule
Case & ET-AC & LQR\(+\)DOB & RMS\((\Delta u)\) & updates\\
\midrule
Nominal & \(5.76\) & \(5.74\) & \(0.174\) & \(1252\)\\
Mismatch, \(\times0.7\) & \(4.45\) & \(4.43\) & \(0.134\) & \(1274\)\\
Mismatch, \(\times1.3\) & \(8.17\) & \(8.14\) & \(0.244\) & \(1226\)\\
Noise, \(\sigma_{n}=10^{-3}\) & \(5.77\) & \(5.75\) & \(0.312\) & \(2681\)\\
Noise, \(\sigma_{n}=10^{-2}\) & \(6.40\) & \(6.40\) & \(2.60\) & \(2798\)\\
\bottomrule
\end{tabular}
\end{table}

\subsection{On-Line Re-Weighting of the Cost}
\label{subsec:reweight}

\begin{figure}[!tb]
\centering
\includegraphics[width=0.70\textwidth,height=0.72\textheight,keepaspectratio]{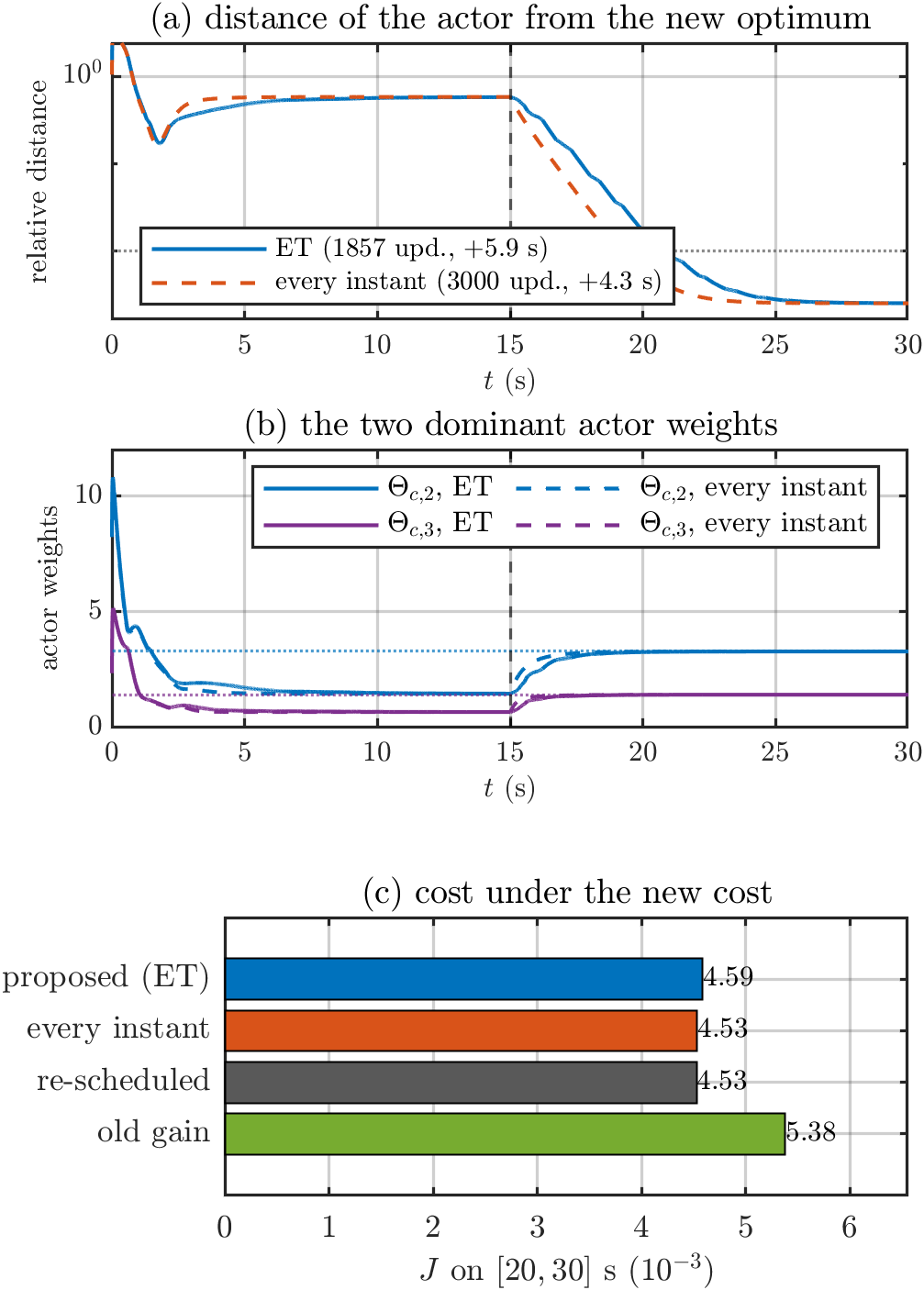}
\caption{Re-weighting from \(Q\) to \(3Q\) at \(t=15\)~s. (a) Distance of the actor from \(\Theta^{*}_{new}\) of \eqref{eq:new_optimum} for the proposed law and for the same law updated at every sampling instant; the counts in the legend are the weight updates over the \(30\)~s. (b) The two dominant actor weights leaving the old optimum (dotted: the new optimum). (c) Cost on \([20,30]\)~s under the new cost for the proposed law, the same law updated at every instant, the controller re-scheduled to \(K^{*}_{new}\) and the one left at the old gain.}
\label{fig:reweight}
\end{figure}

The last experiment tests the one premise the paper does relax, and on a coating line it is the commonest reason to re-tune: a recipe change. An adaptive critic that re-optimises after a change of the cost, without re-solving the Riccati equation, has been developed for single-network designs \citep{Tiwari2018Reoptimised}; what is at stake here is whether the event-triggered implementation keeps that property. The coat-weight target of a product is revised: here the weight on the thickness error is tripled at \(t=15\)~s, \(R\) unchanged, which is the case in which the line is asked to hold the target more tightly and may spend more pump activity to do so, with Riccati solution
\begin{equation}
\Theta^{*}_{new}=\begin{bmatrix}3.23243\\3.29150\\1.42258\end{bmatrix},\qquad
K^{*}_{new}=\begin{bmatrix}1.64575\\1.42258\end{bmatrix}^{\top},
\label{eq:new_optimum}
\end{equation}
and the law is not informed of the change: it evaluates \eqref{eq:residual} with the current cost and nothing else is modified. Fig.~\ref{fig:reweight}(a) measures the response for the proposed law and for the same law with the trigger removed, which updates at every one of the \(3001\) instants, and Fig.~\ref{fig:reweight}(b) shows the two dominant weights themselves. Both laws reach the same \(2.5\times10^{-3}\) of \eqref{eq:new_optimum} at \(t=30\)~s, which is the plateau of the nominal run, so the event-triggered implementation changes the speed of the re-convergence and not its limit. Counted from the change at \(t=15\)~s, the actor of the continuously updated law is within \(10^{-2}\) of the new optimum after \(4.3\)~s and the triggered one after \(5.9\)~s, a factor of \(1.4\); over the same interval the triggered law spends \(1178\) weight updates against \(1501\), a factor of \(1.3\), and over the whole run \(1857\) against \(3000\). That this run asks for more updates than the nominal one of Section~\ref{subsec:triggering} is the mechanism of \eqref{eq:trigger} working rather than a tuning choice: the new optimum has the larger gain, \(\|\Theta^{*}_{new}\|=4.8\) against \(2.0\), so the factor \(1/\|\Theta_{c}\|\) tightens the threshold from \(\sigma(t)\le0.039\) to about \(0.017\) without any parameter being changed. Fig.~\ref{fig:reweight}(c) compares the cost on \([20,30]\)~s under the new cost for the proposed scheme, the same law updated at every instant, the controller re-scheduled to \(K^{*}_{new}\) and the linear-quadratic controller with the old gain: \(4.59\), \(4.53\), \(4.53\) and \(5.38\times10^{-3}\). The law recovers \(94\%\) of the benefit of re-scheduling without a scheduling table, without re-solving \eqref{eq:are} and without knowing when the cost changed; the version that updates at every instant recovers \(99.8\%\) of it and pays \(3000\) updates, and the un-scheduled gain is \(18.7\%\) worse than the re-scheduled one. In thickness terms the tighter weighting drives the film from \(\sigma_{e}=5.76\) to \(4.36\times10^{-3}\) counts (\(0.0026\%\) of the target), i.e. it trades pump activity for uniformity as instructed; a gain schedule would have had to be recomputed and downloaded to the line for the same effect.

The same premise covers a change in the other direction, once the actor carries the \(R^{-1}\) of the optimal gain \eqref{eq:actor}: raising \(R\) weights the pump effort more heavily and the law re-converges to the Riccati optimum of the new cost. Table~\ref{tab:resweep} reports \(Q\) fixed and \(R\in\{1,1.5,2,3\}\): the learned actor ends \(2.49\times10^{-3}\) from \(\Theta^{*}(R)\) in every case, and the value does not depend on \(R\): it is the contraction \(\lambda_{c2}/(\lambda_{c1}+\lambda_{c2})\) of the actor fixed point derived in Section~\ref{subsec:weights_sim}, not a residual failure to converge, the critic being within \(10^{-5}\) each time. The peak control falls from \(1001.7\) to \(452.6\) as the penalty on the learned input grows, and the thickness error \(\sigma_{e}\) rises from \(5.76\) to \(7.34\times10^{-3}\) counts, which is the trade the recipe asked for. A mid-run change behaves the same way: switching \(R\) from \(1\) to \(2\) at \(t=15\)~s leaves the actor \(2.7\times10^{-3}\) from \(\Theta^{*}(2)\) and recovers \(94\%\) of the benefit of re-scheduling the gain, and a switch to \(R=3\) recovers \(98\%\), against \(10\%\) and \(26\%\) by which the un-scheduled gain is worse. The relaxation of (P1) is therefore a property of the cost rather than of one particular change of it.

\begin{table}[!tb]
\centering
\caption{Re-weighting of the control weight: the cost is $(Q,R)$ with $Q=[2,1;1,1]$ and $R$ as listed, each run from $t=0$. $\sigma_{e}$ and $\max|e_{1}|$ are in $10^{-3}$ counts over the last $5$~s; the last column is $\|\Theta_{c}(30)-\Theta^{*}(R)\|/\|\Theta^{*}(R)\|$, the distance of the learned actor to the Riccati optimum of the same cost, computed from \eqref{eq:are}.}
\label{tab:resweep}
\footnotesize
\setlength{\tabcolsep}{4pt}
\begin{tabular}{@{}cccccc@{}}
\toprule
$R$ & $\sigma_{e}$ & $\max|e_{1}|$ & $\max|u|$ & updates & dist.\ to $\Theta^{*}(R)$\\
\midrule
1.0 & $5.76$ & $8.55$ & $1001.7$ & 1252 & $2.49\times10^{-3}$\\
1.5 & $6.39$ & $8.93$ & $731.0$ & 1219 & $2.49\times10^{-3}$\\
2.0 & $6.81$ & $9.13$ & $592.8$ & 1216 & $2.49\times10^{-3}$\\
3.0 & $7.34$ & $9.87$ & $452.6$ & 1194 & $2.49\times10^{-3}$\\
\bottomrule
\end{tabular}
\end{table}

\section{Conclusion}
\label{sec:conclusion}

The problem addressed here is the thickness uniformity of a roll-to-roll slot die coating line under the periodic gap and pump-rate disturbances that its mechanics impose. The disturbances are small but persistent at frequencies set by the rollers and the stepper drive, so rejecting them requires a controller that works from the single measurement the line provides. A third-order disturbance observer has been implemented in output-feedback, error-coordinate form, so that the mean grey level of backlit camera images of the coated web suffices, and its accuracy has been quantified in scaled coordinates: state channels of order \(\nu^{3}\) and \(\nu^{2}\), disturbance channel of order \(\nu\), with constants uniform in the time constant, the bounds at the operating point lying within factors of 13 and 40 of the observed errors. The observer has been embedded, with an actor-critic law and an error-variation trigger, in a composite controller whose excitation is verified offline on a fixed data set, so that no probing signal is injected into the process. On the identified dynamics the film is held to \(\sigma_{e}=5.8\times10^{-3}\) counts, i.e. \(0.0035\%\) of the \(5\)-$\mu$m target, against an open-loop variation of \(0.057\%\): a rejection by a factor of \(16\), or \(24\)~dB, at the disturbance frequencies, with \(58\%\) of the instants requiring no update and the actor converging to within \(0.25\%\) of the Riccati gain. A change of the coat-weight recipe during operation is absorbed by the law, which recovers \(94\%\) of what a re-scheduled controller achieves, at the price of a re-convergence \(1.4\) times slower than that of the same law updated at every instant and of \(38\%\) fewer weight updates.

The limitations bound these claims. Only matched disturbances are considered; the input \(u_{d}\) of \citet{Roll} would be needed to cancel a gap perturbation in the gap channel rather than through the pump, which is the natural next step. The residual is evaluated on the design model, so the method is model-based: under mismatch the learned gain stays at the nominal Riccati gain and adds no robustness beyond the observer, and the data set is a model-generated grid rather than measured trajectories. Condition (C1) caps the margin at \(\beta_{val}=0.157\) on the parameters of the study; since the cap depends on the design constant \(g_{M}\) and not on the plant, it can be raised at the price of more frequent updates, so the certificate fixes the fraction of updates the scheme may skip and not the thickness accuracy. Camera noise costs most of the saving, which falls from \(58\%\) to \(7\%\) at \(10^{-2}\) counts because the test monitors the state the observer contaminates, and the start-up peak follows from the uninformative initialization and is removed by a smaller \(\|\Theta(0)\|\) with the capped threshold. Finally, the study is a simulation of the identified model: no closed-loop run on the line is reported, so the absolute thickness figures inherit its idealizations.

Future work will (i) extend the scheme to mismatched disturbances through \(u_{d}\) of \citet{Roll}, (ii) replace the model-based residual by an integral Bellman formulation over measured trajectories, which is what would make the ``model-free'' reading legitimate, (iii) filter the triggering signal, (iv) include input saturation and rate limits, for which the quadratic basis is no longer exact, and (v) validate on an experimental coating platform.

\section*{Acknowledgements}
The photograph in Fig.~1 is the authors' own and was published in the
earlier description of this coating line \citep{Roll}; the authors thank
C.~Passmore, A.~I.~Campbell, J.~Howse, J.~A.~Rossiter, S.~Ebbens and
G.~Panoutsos, its co-authors, for their agreement to its reproduction here.

\section*{Declarations}

\noindent\textbf{Funding.} This research received no specific grant from any
funding agency in the public, commercial, or not-for-profit sectors.

\noindent\textbf{Competing interests.} The authors report there are no
competing interests to declare.

\noindent\textbf{Ethics approval.} Not applicable: this study did not involve
human participants or animals.

\noindent\textbf{Consent to participate.} Not applicable.

\noindent\textbf{Consent for publication.} Not applicable.

\noindent\textbf{Data availability.} The data that support the findings of this
study are openly available in the Code-for-ET repository at
\url{https://github.com/bjzh123/Code-for-ET}.

\noindent\textbf{Code availability.} The MATLAB code and the Simulink model
that support the findings of this study are openly available at
\url{https://github.com/bjzh123/Code-for-ET}.

\noindent\textbf{Authors' contributions.} Z.~Sun: Conceptualization, Data
curation, Formal analysis, Investigation, Software, Writing -- original
draft. H.~Ji: Methodology, Writing -- review \& editing. T.~Gong: Writing
-- review \& editing, Supervision. H.~Ma: Writing -- review \& editing,
Project administration, Supervision. N.~Bai: Writing -- review \& editing,
Supervision, Validation. Z.~Tang: Conceptualization, Supervision, Writing
-- review \& editing.

\noindent\textbf{Declaration of generative AI use.} The authors used an
AI-based language assistant to edit the language of the manuscript, to check
the internal consistency of the reported numbers, and to prepare the LaTeX
source. The assistant was not used to generate the scientific content, the
derivations, the results or the figures. The authors verified every change
and take full responsibility for the published work.

\bibliographystyle{abbrvnat}
\bibliography{ref}

@article{Review,
  author  = {Ding, X. and Liu, J. and Harris, T. A. L.},
  title   = {A review of the operating limits in slot die coating processes},
  journal = {AIChE Journal},
  year    = {2016},
  volume  = {62},
  number  = {7},
  pages   = {2508--2524},
  doi     = {10.1002/aic.15268}
}

@article{Reynolds2021,
  author  = {Reynolds, C. D. and Slater, P. R. and Hare, S. D. and Simmons, M. J.
             and Kendrick, E.},
  title   = {A review of metrology in lithium-ion electrode coating processes},
  journal = {Materials \& Design},
  year    = {2021},
  volume  = {209},
  pages   = {109971},
  doi     = {10.1016/j.matdes.2021.109971}
}

@inproceedings{Zeng2015,
  author    = {Zeng, W. and Li, S. and Wang, Z.},
  title     = {Characterization of syringe-pump-driven versus pressure-driven
               microfluidic flows},
  booktitle = {Proc. Int. Conf. Fluid Power Mechatronics (FPM)},
  address   = {Harbin, China},
  year      = {2015},
  pages     = {711--715},
  doi       = {10.1109/FPM.2015.7337217}
}

@article{Capes1995,
  author  = {Capes, D. F. and Dunster, K. R. and Sunderland, V. B. and McMillan, D.
             and Colditz, P. B. and McDonald, C.},
  title   = {Fluctuations in syringe-pump infusions: association with blood
             pressure variations in infants},
  journal = {American Journal of Health-System Pharmacy},
  year    = {1995},
  volume  = {52},
  number  = {15},
  pages   = {1646--1653}
}

@article{VanOverschee1994,
  author  = {Van Overschee, P. and De Moor, B.},
  title   = {{N4SID}: subspace algorithms for the identification of combined
             deterministic-stochastic systems},
  journal = {Automatica},
  year    = {1994},
  volume  = {30},
  number  = {1},
  pages   = {75--93},
  doi     = {10.1016/0005-1098(94)90230-5}
}

@article{Li_2020,
  author  = {Li, Hengyue and Zuo, Chuantian and Scully, Andrew D. and
             Angmo, Dechan and Yang, Junliang and Gao, Mei},
  title   = {Recent progress towards roll-to-roll manufacturing of perovskite
             solar cells using slot-die processing},
  journal = {Flexible and Printed Electronics},
  year    = {2020},
  volume  = {5},
  number  = {1},
  pages   = {014006},
  doi     = {10.1088/2058-8585/ab639e}
}

@article{Scalable,
  author  = {Whitaker, James B. and Kim, Dong Hoe and Larson, Bryon W. and
             Zhang, Fei and Berry, Joseph J. and van Hest, Maikel F. A. M. and
             Zhu, Kai},
  title   = {Scalable slot-die coating of high performance perovskite solar cells},
  journal = {Sustainable Energy \& Fuels},
  year    = {2018},
  volume  = {2},
  number  = {11},
  pages   = {2442--2449},
  doi     = {10.1039/c8se00368h}
}

@article{ResponsePeriodicDisturbances,
  author  = {Romero, O. J. and Carvalho, M. S.},
  title   = {Response of slot coating flows to periodic disturbances},
  journal = {Chemical Engineering Science},
  year    = {2008},
  volume  = {63},
  number  = {8},
  pages   = {2161--2173},
  doi     = {10.1016/j.ces.2008.01.012}
}

@article{ResponseGapDisturbances,
  author  = {Lee, S. and Nam, J.},
  title   = {Response of slot coating flow to gap disturbances: effects of
             fluid properties},
  journal = {Journal of Coatings Technology and Research},
  year    = {2015},
  volume  = {12},
  number  = {6},
  pages   = {949--958},
  doi     = {10.1007/s11998-015-9684-1}
}

@article{LowFlowTheory,
  author  = {Carvalho, Marcio S. and Kheshgi, Haroon S.},
  title   = {Low-flow limit in slot coating: theory and experiments},
  journal = {AIChE Journal},
  year    = {2000},
  volume  = {46},
  number  = {10},
  pages   = {1907--1917},
  doi     = {10.1002/aic.690461003}
}

@article{LowFlowDiluteSolutions,
  author  = {Romero, O. J. and Suszynski, W. J. and Scriven, L. E. and
             Carvalho, M. S.},
  title   = {Low-flow limit in slot coating of dilute solutions of high
             molecular weight polymer},
  journal = {Journal of Non-Newtonian Fluid Mechanics},
  year    = {2004},
  volume  = {118},
  number  = {2--3},
  pages   = {137--156},
  doi     = {10.1016/j.jnnfm.2004.03.004}
}

@article{FlowEffect,
  author  = {Nam, Jaewook and Carvalho, Marcio S.},
  title   = {Flow in tensioned-web-over-slot die coating: effect of die lip design},
  journal = {Chemical Engineering Science},
  year    = {2010},
  volume  = {65},
  number  = {13},
  pages   = {3957--3971},
  doi     = {10.1016/j.ces.2010.03.032}
}

@article{Tang2019AMB,
  author  = {Tang, Ze-zhi and Yu, Yuan-jin and Li, Zhen-hong and Ding, Zheng-tao},
  title   = {Disturbance rejection via iterative learning control with a
             disturbance observer for active magnetic bearing systems},
  journal = {Frontiers of Information Technology \& Electronic Engineering},
  year    = {2019},
  volume  = {20},
  number  = {1},
  pages   = {131--140},
  doi     = {10.1631/FITEE.1800558}
}

@article{AutomaticDetection,
  author  = {Hong, Hyeyoung and Nam, Jaewook},
  title   = {Automatic detection of contact lines in slot coating flows},
  journal = {AIChE Journal},
  year    = {2017},
  volume  = {63},
  number  = {6},
  pages   = {2440--2450},
  doi     = {10.1002/aic.15612}
}

@article{DOBCOverview,
  author  = {Chen, Wen-Hua and Yang, Jun and Guo, Lei and Li, Shihua},
  title   = {Disturbance-observer-based control and related methods---an overview},
  journal = {IEEE Transactions on Industrial Electronics},
  year    = {2016},
  volume  = {63},
  number  = {2},
  pages   = {1083--1095},
  doi     = {10.1109/TIE.2015.2478397}
}

@book{DOBCMethod,
  author    = {Li, Shihua and Yang, Jun and Chen, Wen-Hua and Chen, Xian-Sheng},
  title     = {Disturbance Observer-Based Control: Methods and Applications},
  publisher = {CRC Press},
  address   = {Boca Raton, FL, USA},
  year      = {2014},
  doi       = {10.1201/b16571}
}

@article{DOBCApplication,
  author  = {Sariyildiz, Emre and Oboe, Roberto and Ohnishi, Kouhei},
  title   = {Disturbance observer-based robust control and its applications:
             35th anniversary overview},
  journal = {IEEE Transactions on Industrial Electronics},
  year    = {2020},
  volume  = {67},
  number  = {3},
  pages   = {2042--2053},
  doi     = {10.1109/TIE.2019.2903752}
}

@article{Event,
  author  = {Yang, Jun and Sun, Jiankun and Zheng, Wei Xing and Li, Shihua},
  title   = {Periodic event-triggered robust output feedback control for
             nonlinear uncertain systems with time-varying disturbance},
  journal = {Automatica},
  year    = {2018},
  volume  = {94},
  pages   = {324--333},
  doi     = {10.1016/j.automatica.2018.04.042}
}

@misc{Roll,
  author       = {Tang, Zezhi and Passmore, Christopher and Campbell, Andrew I.
                  and Howse, Jonathan and Rossiter, J. Anthony and
                  Ebbens, Stephen and Panoutsos, George},
  title        = {Disturbance observer-based tracking control for roll-to-roll
                  slot die coating systems under gap and pump rate disturbances},
  year         = {2026},
  howpublished = {arXiv:2601.08488},
  note         = {Preprint}
}

@inproceedings{SlotTracking,
  author    = {Tang, Zezhi and Passmore, Christopher and Rossiter, J. Anthony
               and Ebbens, Stephen and Dunderdale, Gary and Panoutsos, George},
  title     = {Disturbance observer-based optimal tracking control for slot
               coating process with mismatched input disturbances},
  booktitle = {Proc. UKACC 14th Int. Conf. Control (CONTROL)},
  address   = {Southampton, U.K.},
  year      = {2024},
  pages     = {55--56},
  doi       = {10.1109/CONTROL60310.2024.10531965}
}

@inproceedings{TimeDelay,
  author    = {Tang, Zezhi and Rossiter, J. Anthony and Jin, Xin and
               Zhang, Benyuan and Panoutsos, George},
  title     = {Output tracking for uncertain time-delay systems via robust
               reinforcement learning control},
  booktitle = {Proc. 43rd Chinese Control Conf. (CCC)},
  address   = {Kunming, China},
  year      = {2024},
  pages     = {2219--2226},
  doi       = {10.23919/CCC63176.2024.10662811}
}

@article{RL,
  author  = {Lewis, Frank L. and Vrabie, Draguna},
  title   = {Reinforcement learning and adaptive dynamic programming for
             feedback control},
  journal = {IEEE Circuits and Systems Magazine},
  year    = {2009},
  volume  = {9},
  number  = {3},
  pages   = {32--50},
  doi     = {10.1109/MCAS.2009.933854}
}

@article{RLSurvey,
  author  = {Kiumarsi, Bahare and Vamvoudakis, Kyriakos G. and
             Modares, Hamidreza and Lewis, Frank L.},
  title   = {Optimal and autonomous control using reinforcement learning:
             a survey},
  journal = {IEEE Transactions on Neural Networks and Learning Systems},
  year    = {2018},
  volume  = {29},
  number  = {6},
  pages   = {2042--2062},
  doi     = {10.1109/TNNLS.2017.2773458}
}

@inproceedings{Tang2024MismatchedTracking,
  author    = {Tang, Zezhi and Rossiter, J. Anthony and Panoutsos, George},
  title     = {A Reinforcement Learning-Based Approach for Optimal Output
               Tracking in Uncertain Nonlinear Systems with Mismatched
               Disturbances},
  booktitle = {2024 UKACC 14th International Conference on Control (CONTROL)},
  address   = {Winchester, UK},
  year      = {2024},
  pages     = {169--174},
  doi       = {10.1109/CONTROL60310.2024.10532060}
}

@article{ACSurvey,
  author  = {Wang, Ding and He, Haibo and Liu, Derong},
  title   = {Adaptive critic nonlinear robust control: a survey},
  journal = {IEEE Transactions on Cybernetics},
  year    = {2017},
  volume  = {47},
  number  = {10},
  pages   = {3429--3451},
  doi     = {10.1109/TCYB.2017.2712188}
}

@inproceedings{NoPE,
  author    = {Chowdhary, Girish and Johnson, Eric},
  title     = {Concurrent learning for convergence in adaptive control without
               persistency of excitation},
  booktitle = {Proc. 49th IEEE Conf. Decision Control (CDC)},
  address   = {Atlanta, GA, USA},
  year      = {2010},
  pages     = {3674--3679},
  doi       = {10.1109/CDC.2010.5717148}
}

@article{ADP,
  author  = {Jiang, Yu and Jiang, Zhong-Ping},
  title   = {Robust adaptive dynamic programming and feedback stabilization of
             nonlinear systems},
  journal = {IEEE Transactions on Neural Networks and Learning Systems},
  year    = {2014},
  volume  = {25},
  number  = {5},
  pages   = {882--893},
  doi     = {10.1109/TNNLS.2013.2294968}
}

@article{RLADP,
  author  = {Ran, Maopeng and Li, Juncheng and Xie, Lihua},
  title   = {Reinforcement-learning-based disturbance rejection control for
             uncertain nonlinear systems},
  journal = {IEEE Transactions on Cybernetics},
  year    = {2022},
  volume  = {52},
  number  = {9},
  pages   = {9621--9633},
  doi     = {10.1109/TCYB.2021.3060736}
}

@inproceedings{Tang2024Stabilization,
  author    = {Tang, Zezhi and Rossiter, J. Anthony and Dong, Yi and
               Panoutsos, George},
  title     = {Reinforcement Learning-Based Output Stabilization Control for
               Nonlinear Systems With Generalized Disturbances},
  booktitle = {2024 IEEE International Conference on Industrial Technology
               (ICIT)},
  address   = {Bristol, UK},
  year      = {2024},
  pages     = {1--6},
  doi       = {10.1109/ICIT58233.2024.10540609}
}

@article{ET_DOBRL_Backstep,
  author  = {Li, Ming-Yue and Xu, Bo and Hou, Zhongsheng},
  title   = {Event-triggered optimal control of nonlinear systems via
             disturbance observer-based reinforcement learning backstepping
             approach},
  journal = {International Journal of Adaptive Control and Signal Processing},
  year    = {2026},
  volume  = {40},
  number  = {3},
  pages   = {597--611},
  doi     = {10.1002/acs.70014}
}

@article{EventADP,
  author  = {Zhang, Qichao and Zhao, Dongbin and Wang, Ding},
  title   = {Event-based robust control for uncertain nonlinear systems using
             adaptive dynamic programming},
  journal = {IEEE Transactions on Neural Networks and Learning Systems},
  year    = {2018},
  volume  = {29},
  number  = {1},
  pages   = {37--50},
  doi     = {10.1109/TNNLS.2016.2614002}
}

@article{AdCritic,
  author  = {Yang, Xiong and He, Haibo},
  title   = {Adaptive critic designs for event-triggered robust control of
             nonlinear systems with unknown dynamics},
  journal = {IEEE Transactions on Cybernetics},
  year    = {2019},
  volume  = {49},
  number  = {6},
  pages   = {2255--2267},
  doi     = {10.1109/TCYB.2018.2823199}
}

@article{Han2009,
  author  = {Han, Jingqing},
  title   = {From {PID} to active disturbance rejection control},
  journal = {IEEE Transactions on Industrial Electronics},
  year    = {2009},
  volume  = {56},
  number  = {3},
  pages   = {900--906},
  doi     = {10.1109/TIE.2008.2009568}
}

@inproceedings{Gao2003,
  author    = {Gao, Zhiqiang},
  title     = {Scaling and bandwidth-parameterization based controller tuning},
  booktitle = {Proc. American Control Conf. (ACC)},
  address   = {Denver, CO, USA},
  year      = {2003},
  volume    = {6},
  pages     = {4989--4996},
  doi       = {10.1109/ACC.2003.1242516}
}

@article{Tabuada2007,
  author  = {Tabuada, Paulo},
  title   = {Event-triggered real-time scheduling of stabilizing control tasks},
  journal = {IEEE Transactions on Automatic Control},
  year    = {2007},
  volume  = {52},
  number  = {9},
  pages   = {1680--1685},
  doi     = {10.1109/TAC.2007.904277}
}

@article{Girard2015,
  author  = {Girard, Antoine},
  title   = {Dynamic triggering mechanisms for event-triggered control},
  journal = {IEEE Transactions on Automatic Control},
  year    = {2015},
  volume  = {60},
  number  = {7},
  pages   = {1992--1997},
  doi     = {10.1109/TAC.2014.2366855}
}

@article{VamvoudakisLewis2010,
  author  = {Vamvoudakis, Kyriakos G. and Lewis, Frank L.},
  title   = {Online actor-critic algorithm to solve the continuous-time
             infinite horizon optimal control problem},
  journal = {Automatica},
  year    = {2010},
  volume  = {46},
  number  = {5},
  pages   = {878--888},
  doi     = {10.1016/j.automatica.2010.02.018}
}

@article{Lewis2012,
  author  = {Lewis, Frank L. and Vrabie, Draguna and Vamvoudakis, Kyriakos G.},
  title   = {Reinforcement learning and feedback control: using natural decision
             methods to design optimal adaptive controllers},
  journal = {IEEE Control Systems Magazine},
  year    = {2012},
  volume  = {32},
  number  = {6},
  pages   = {76--105},
  doi     = {10.1109/MCS.2012.2214134}
}

@article{Chan2026ADPManipulators,
  author  = {Chan, Chi Pui and Bai, Ningwei and Yin, Qichen and Wang, Junan
             and Hu, Boming and Yan, Yunda and Tang, Zezhi},
  title   = {Reinforcement Learning Based Optimal Control: A Survey of Adaptive
             Dynamic Programming for Manipulators and Wheeled Mobile Robots},
  journal = {Advanced Mechatronics},
  year    = {2026},
  volume  = {1},
  number  = {1},
  doi     = {10.53941/am.2026.100001}
}

@book{Goebel2012,
  author    = {Goebel, Rafal and Sanfelice, Ricardo G. and Teel, Andrew R.},
  title     = {Hybrid Dynamical Systems: Modeling, Stability, and Robustness},
  publisher = {Princeton University Press},
  address   = {Princeton, NJ, USA},
  year      = {2012},
  doi       = {10.23943/princeton/9780691153896.001.0001}
}

@article{Xu2021DisturbanceObserver,
  author  = {Xu, Tianbo and Gao, Xianwen and Qi, Wenhai},
  title   = {Anti-disturbance control for time-varying delayed semi-{M}arkovian
             jump systems with saturation and generally uncertain transition
             rates via disturbance observer},
  journal = {International Journal of Systems Science},
  year    = {2021},
  volume  = {52},
  number  = {7},
  pages   = {1251--1269},
  doi     = {10.1080/00207721.2020.1793235}
}

@article{Sasaki2020DOB,
  author  = {Sasaki, Kazuya},
  title   = {Disturbance observer-based control of {UAV}s with prescribed
             performance},
  journal = {International Journal of Systems Science},
  year    = {2020},
  volume  = {51},
  number  = {5},
  pages   = {939--957},
  doi     = {10.1080/00207721.2020.1746436}
}

@article{Zhao2017ObserverCritic,
  author  = {Zhao, Bo and Liu, Derong and Yang, Xiong and Li, Yuanchun},
  title   = {Observer-critic structure-based adaptive dynamic programming for
             decentralised tracking control of unknown large-scale nonlinear
             systems},
  journal = {International Journal of Systems Science},
  year    = {2017},
  volume  = {48},
  number  = {9},
  pages   = {1978--1989},
  doi     = {10.1080/00207721.2017.1296982}
}

@article{Tiwari2018Reoptimised,
  author  = {Tiwari, Shivendra N. and Padhi, Radhakant},
  title   = {Optimal and robust control of a class of nonlinear systems using
             dynamically re-optimised single network adaptive critic design},
  journal = {International Journal of Systems Science},
  year    = {2018},
  volume  = {49},
  number  = {2},
  pages   = {246--263},
  doi     = {10.1080/00207721.2017.1408871}
}

@misc{Chan2026ADPRobotics,
  author       = {Chan, Chi Pui and Bai, Ningwei and Yin, Qichen and Wang,
                  Junan and Ning, Bo and Hu, Boming and Yan, Yunda and Tang,
                  Zezhi},
  title        = {Reinforcement Learning Based Optimal Control: A Survey on
                  Adaptive Dynamic Programming in Robotics},
  howpublished = {TechRxiv preprint},
  year         = {2026},
  doi          = {10.36227/techrxiv.176858022.29887326/v1}
}

@article{Sathishkumar2022ET,
  author  = {Sathishkumar, M. and Liu, Yen-Chen},
  title   = {Resilient adaptive event-triggered dissipative control for
             networked control systems with {DoS} attacks},
  journal = {International Journal of Systems Science},
  year    = {2022},
  volume  = {53},
  number  = {7},
  pages   = {1562--1578},
  doi     = {10.1080/00207721.2021.2017508}
}

@article{Hu2017IntermittentET,
  author  = {Hu, Aihua and Cao, Jinde},
  title   = {Consensus of multi-agent systems via intermittent event-triggered
             control},
  journal = {International Journal of Systems Science},
  year    = {2017},
  volume  = {48},
  number  = {2},
  pages   = {280--287},
  doi     = {10.1080/00207721.2016.1179817}
}

\end{document}